\documentclass[10pt,twocolumn,letterpaper]{article}

\usepackage[pagenumbers]{cvpr} % camera-ready layout with page numbers: authors shown, no line numbers or review header

\makeatletter
\patchcmd{\@maketitle}{\vskip .375in}{\vspace*{-0.3in}}{}{\PackageWarning{main_arxiv}{title spacing patch failed}}
\makeatother

\definecolor{cvprblue}{rgb}{0.21,0.49,0.74}
\usepackage[breaklinks,colorlinks,allcolors=cvprblue]{hyperref} % no pagebackref: plain reference list

\def\confName{CVPR}
\def\confYear{2027}

\usepackage{xspace}
\usepackage{amsmath,amssymb}
\usepackage{multirow}
\usepackage{colortbl}
\definecolor{groupbg}{HTML}{ECEAF6}
\definecolor{oursbg}{HTML}{F3F1FC}

\definecolor{plarpurple}{HTML}{6250D6}     % same purple as the star in the figure

\definecolor{lboard}{HTML}{6250D6}   % board: purple
\definecolor{lmove}{HTML}{0F7F73}    % move: teal
\definecolor{ldist}{HTML}{B85A12}    % distance: orange
\definecolor{ldead}{HTML}{B0285A}    % dead-end: raspberry

\definecolor{membg}{HTML}{E6F4EA}
\definecolor{memgain}{HTML}{1E7B3A}

\newcommand{\name}[1]{\textsc{PLAR}\xspace}
\newcommand{\subfigref}[2]{\namecref{#1}~\hyperref[#1]{\ref*{#1}#2}}

\title{Look Ahead, Speak Once: Latent Reasoning Distilled from Privileged Solver Plans for Long-Horizon Visual Puzzles}

\usepackage{graphicx}
\newcommand{\iconlink}[3]{\href{#2}{\raisebox{-0.18em}{\includegraphics[height=1.05em]{logos/#1}}\,\texttt{#3}}}

\author{
Amirhossein Abaskohi\textsuperscript{1,*}\qquad
Yuhang He\textsuperscript{2}\qquad
Neel Joshi\textsuperscript{2}\\
Peter West\textsuperscript{1}\qquad
Giuseppe Carenini\textsuperscript{1}\qquad
Vibhav Vineet\textsuperscript{2}\\[0.55em]
{\normalsize
\raisebox{-0.24em}{\includegraphics[height=1.15em]{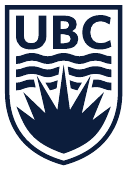}}\,\textsuperscript{1}The University of British Columbia\qquad
\raisebox{-0.1em}{\includegraphics[height=0.85em]{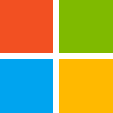}}\,\textsuperscript{2}Microsoft Research}\\[0.35em]
{\small\textsuperscript{*}Corresponding author:\ \href{mailto:aabaskoh@cs.ubc.ca}{\raisebox{-0.15em}{\includegraphics[height=0.95em]{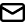}}\,\texttt{aabaskoh@cs.ubc.ca}}}\\[0.8em]
{\small
\iconlink{globe}{https://amirabaskohi.github.io/PLAR/}{amirabaskohi.github.io/PLAR}\hspace{1.6em}
\iconlink{github}{https://github.com/AmirAbaskohi/PLAR}{AmirAbaskohi/PLAR}\hspace{1.6em}
\iconlink{hf}{https://huggingface.co/collections/AmirhosseinAbaskohi/plar}{AmirhosseinAbaskohi/PLAR}}
}

\begin{document}
\maketitle
\begin{abstract}
Vision-language agents solve long-horizon visual puzzles better when they reason before acting, but explicit reasoning incurs thousands of tokens per move, and fine-tuning agents to write out their reasoning generalizes poorly. Latent reasoning is far cheaper, yet it is unclear what latent steps should contain, and agents often ignore them. In puzzles and games, however, the correct reasoning is available during training: the game engine knows the true state, and an exact solver knows the optimal plan. We introduce \name{}, which \textbf{distills this privileged reasoner into the latent reasoning of a visual agent}. Each group of latents is trained to decode the board after one more planned move, forming a multi-step lookahead. A latent bottleneck, an attention mask that lets the action attend only to the latents, forces the agent to act through it. For puzzles that show the full board only on the first screen, such as a maze whose map is visible at the start but afterwards only around the agent, a few latents are carried across moves as a memory, and reinforcement learning refines the agent on its own play. On harder puzzles unseen in training, \name{} with Qwen3-VL-4B reaches $60\%$ success with \textbf{only $10$ latents per move}, versus $49\%$ for action-only fine-tuning and $32\%$ for a text world model writing $486$ tokens per move, and outperforms latent reasoning without step targets (e.g., Coconut) and latents that predict future screen features, across five models from three families. With the same number of latents, \textbf{the gain comes from looking ahead}: latents that only encode the current board help little, and success grows with more lookahead steps at test time. On memory puzzles, the memory \textbf{raises success from $34\%$ to $72\%$} over the same training without it, and reinforcement learning \textbf{lifts the harder puzzles from $60\%$ to $67\%$}\footnote{Part of this work was done during an internship at Microsoft Research (MSR), Redmond Lab.}.
\end{abstract}
\begin{figure}[t]
  \centering
  \includegraphics[width=0.9\linewidth]{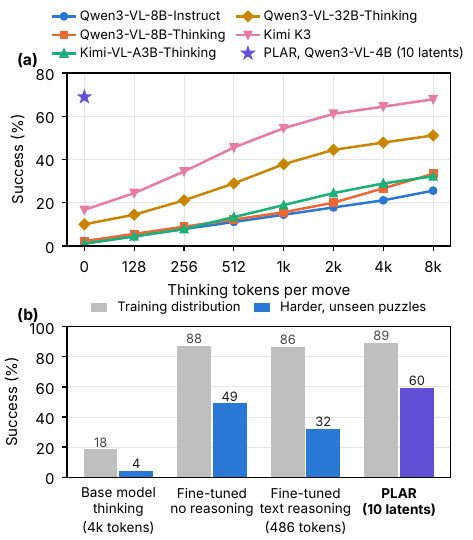}
  \caption{\textbf{Thinking helps visual agents, but costs thousands of tokens per move.} \textbf{(a)} Success of untrained Qwen3-VL~\cite{bai2025qwen3vltechnicalreport}, Kimi-VL~\cite{kimiteam2025kimivltechnicalreport} and Kimi K3~\cite{kimiteam2026kimik3openfrontier} as the thinking budget grows (mean over Sokoban, sliding puzzle and Lights Out; Appendix~\ref{app:budget}). With $10$ latents, \name{} on Qwen3-VL-4B (\textcolor{plarpurple}{$\bigstar$}) matches Kimi K3 at 8k tokens. \textbf{(b)} Qwen3-VL-4B untrained (4k thinking tokens) and fine-tuned with no reasoning, written reasoning, or \name{}. All fine-tuned agents fit the training data; on harder puzzles, \name{} generalizes best and written reasoning falls below none.}
  % \caption{\textbf{Thinking helps visual agents, but costs thousands of tokens per move.} \textbf{(a)} Success of untrained VLMs, Qwen3-VL~\cite{bai2025qwen3vltechnicalreport}, Kimi-VL~\cite{kimiteam2025kimivltechnicalreport} and Kimi K3~\cite{kimiteam2026kimik3openfrontier}, as their thinking budget per move grows (mean over Sokoban, the sliding puzzle and Lights Out; Appendix~\ref{app:budget}). With $10$ latents and no thinking tokens, \name{} on Qwen3-VL-4B (\textcolor{plarpurple}{$\bigstar$}) matches Kimi K3 at 8k thinking tokens per move. \textbf{(b)} Qwen3-VL-4B untrained with 4k thinking tokens, and fine-tuned on the same data without reasoning, with written reasoning, or with \name{}. All fine-tuned agents fit the training distribution; on harder, unseen puzzles, \name{} generalizes best, while written reasoning falls below no reasoning at all.}
  % \caption{\textbf{Thinking helps visual agents, but costs thousands of tokens per move.} \textbf{(a)} Untrained VLMs~\cite{bai2025qwen3vltechnicalreport,kimiteam2025kimivltechnicalreport,kimiteam2026kimik3openfrontier} with a growing thinking budget per move (mean over Sokoban, sliding puzzle and Lights Out; Appendix~\ref:budget}). With $10$ latents and no thinking tokens, \name{} (\textcolor{plarpurple}{$\bigstar$}, Qwen3-VL-4B) matches Kimi K3 at 8k tokens. \textbf{(b)} Qwen3-VL-4B untrained, and fine-tuned on the same data without reasoning, with written reasoning, or with \name{}. On harder, unseen puzzles, \name{} generalizes best, while written reasoning falls below no reasoning.}
  \label{fig:teaser}
  \vspace{-1em}
\end{figure}

\section{Introduction}
\label{sec:intro}

% Many visual tasks are decided not by what is on the screen but by what will be on it a few moves later. In Sokoban, a box pushed against a wall is lost long before the failure is visible; in a sliding puzzle, the right move often makes the board look worse first. Puzzles and games have therefore become a standard testbed for the reasoning of vision-language model (VLM) agents~\cite{paglieri2025balrog,estermann2024puzzles,stojanovski2026reasoning,tong2026gamerl,wang2025vagen}, and they expose a consistent weakness: small VLM agents act on the current screen and rarely anticipate the consequences of their moves~\cite{wang2025vagen,chen-etal-2026-llm-agents-fail}.

Success in many visual tasks depends not on what is on the screen but on what will be there a few moves later. In Sokoban~\cite{culberson1999sokoban}, where an agent pushes boxes onto target squares, a box pushed into a corner can never be moved again, long before the failure is visible; in sliding-tile puzzles~\cite{johnson1879notes} such as the 15-puzzle, where numbered tiles slide into one empty cell until they are in order, the right move often makes the board look worse first. Puzzles and games have therefore become a standard testbed for the reasoning of vision-language model (VLM) agents~\cite{paglieri2025balrog,estermann2024puzzles,stojanovski2026reasoning,tong2026gamerl,wang2025vagen}, and they expose a consistent weakness: small VLM agents act on the current screen and rarely anticipate the consequences of their moves~\cite{wang2025vagen,chen-etal-2026-llm-agents-fail}.

The usual remedy is to reason in text before acting~\cite{wei2022chain,Guo_2025}. Spending more reasoning tokens at test time does improve accuracy~\cite{ICLR2025_1b623663,muennighoff-etal-2025-s1}, but the returns diminish: reasoning models spend many tokens on steps that add nothing~\cite{chen2025do}, and on puzzles beyond a certain complexity their accuracy collapses even when the budget is not exhausted~\cite{shojaee2025the}. For an agent, this cost is paid at \emph{every move} of a long episode. In a preliminary study, we gave five VLMs a budget of up to 8k thinking tokens per move on visual puzzles (\subfigref{fig:teaser}{a}). Success rises with the budget, from $2\%$ to $33\%$ for Qwen3-VL-8B-Thinking, but each step costs thousands of tokens per move, up to $240$k tokens for a 30-move episode, and \textbf{even a frontier model gains only a few points from quadrupling its budget} beyond 2k tokens, well below a perfect score. An agent needs a way to think ahead that is cheap enough to run at every move.

\begin{figure*}[t]
  \centering
  \includegraphics[width=\linewidth]{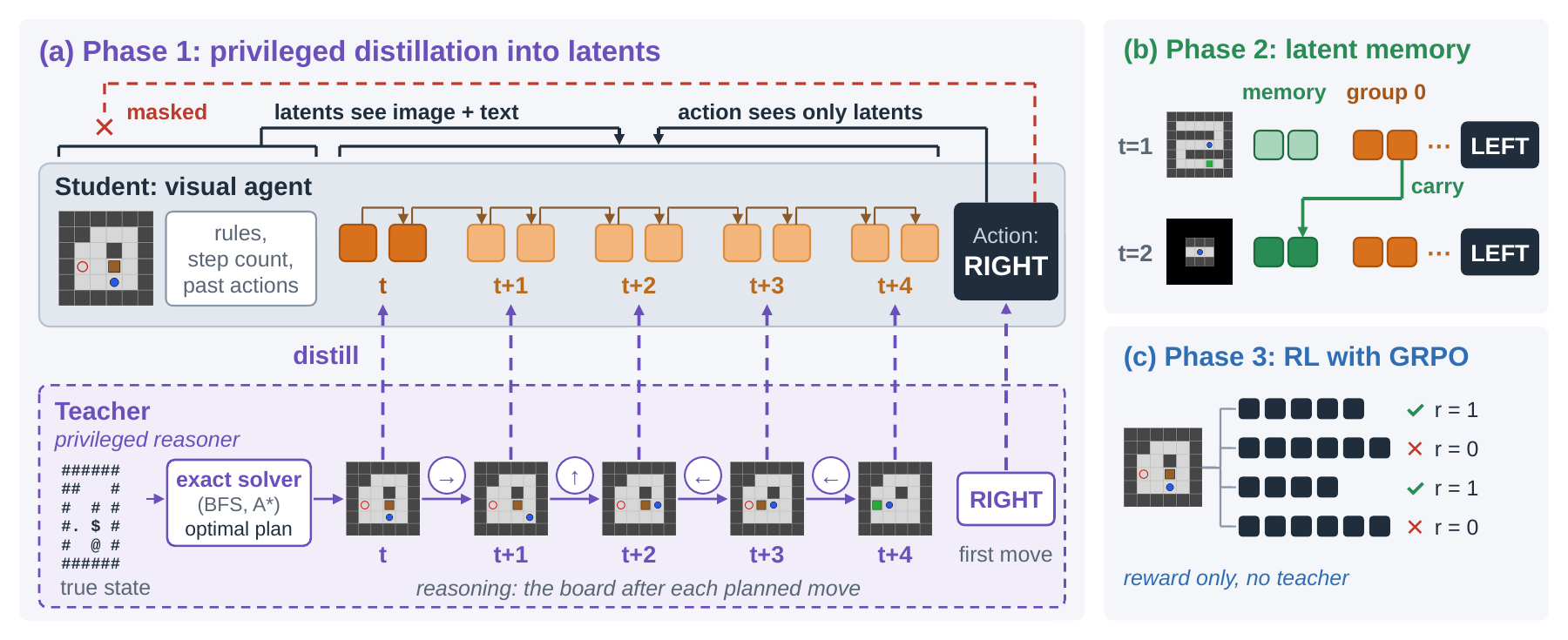}
  \caption{\textbf{Overview of \name{}.} \textbf{(a)} The student reasons in latent groups computed from the screenshot and text; its action sees only the latents. The teacher, used only in training, solves the true state and plays out the optimal plan; the board at each step $t{+}j$ supervises the latent group marked $t{+}j$, and the first planned move supervises the action. \textbf{(b)} At each move, memory is written from group~$0$ (marked $t$ in (a)) and carried forward; here the map is visible only at $t{=}1$. \textbf{(c)} GRPO on the agent's own episodes, rewarded only for solving the puzzle.}
  % \caption{\textbf{Overview of \name{}.} \textbf{(a)} The student, a visual agent, reads the screenshot and the textual context, then runs $(k{+}1)\,m$ latent steps ($k=4$, $m=2$ shown), each feeding its last hidden state back as the next input embedding. The latents attend to the image and the text; the action attends only to the latents (latent bottleneck) and is the only thing the agent writes. The teacher, a privileged reasoner, runs an exact solver on the true symbolic state and reasons by playing out the optimal plan: its reasoning steps are the boards after each planned move. Each board is distilled into the latent group with the same label ($t$ is the current board, $t{+}j$ the board after $j$ moves) through training-only heads, which also predict the planned move and the distance to the goal; the teacher's first move is the action label. Neither the teacher nor the heads are used at test time. \textbf{(b)} In phase~2, memory vectors written from latent group~$t$ are carried to the next decision, starting from a learned initial memory. In this memory maze the map is visible only on the first screen, so later decisions must recover it from the memory. \textbf{(c)} In phase~3, the agent plays each puzzle $G$ times and is updated with GRPO, using each episode's success reward relative to the group mean.}
  \label{fig:method}
  \vspace{-1em}
\end{figure*}

Latent reasoning offers such a way: the agent reasons in a few continuous vectors instead of written tokens~\cite{hao2025training,zhu2025surveylatentreasoning}. To replace written lookahead, however, the latents must hold the right content, and the agent must actually use them, which latent reasoning models often do not~\cite{viveiros2026whatsholdinglatentvisual}. Our key observation is that in puzzles and games, \textbf{the correct reasoning is available during training}. The engine knows the true state and an exact solver the optimal plan; together they form a \emph{privileged reasoner} that reasons through the boards along that plan. We introduce \name{}, which distills this reasoner into the latents of a visual agent (\cref{fig:method}). Each group of latents is trained to decode the exact board after one more planned move, so the latent chain becomes a multi-step lookahead along the solver's plan. The boards and plan are used only as training targets and are never given to the agent at test time, as in learning using privileged information~\cite{VAPNIK2009544,pmlr-v100-chen20a}, whereas prior methods supervise latents with text chains of thought~\cite{hao2025training,shen-etal-2025-codi} or approximate visual features of future frames~\cite{yang2026miragemobileagentsimplicit,li2026visionlanguageagentslearnlatent}. A \emph{latent bottleneck}, an attention mask that lets the action tokens attend only to the latents and not to the image or text, forces the agent to act through this lookahead; without it, the latents are bypassed and extra latent steps bring no gain. \name{} is trained in three phases: (1) distillation of the privileged reasoner into the latents; (2) a \emph{latent memory} that carries latents across moves, for puzzles that show the full board only once and must be solved from memory; and (3) reinforcement learning on the agent's own play, without the reasoner.

On the puzzles of our preliminary study, \name{} reaches $69\%$ with \textbf{only $10$ latents per move}, on par with Kimi K3 at 8k thinking tokens (\subfigref{fig:teaser}{a}). On harder puzzles with longer solutions or larger boards than any seen in training, it improves over action-only fine-tuning by $10.5$ points and over writing the same lookahead in text by $27.5$ points (\subfigref{fig:teaser}{b}). It also outperforms latent reasoning without step targets (e.g., Coconut~\cite{hao2025training}) and latents that predict features of future screens. Our experiments show that, with the same number of latents, \textbf{the gain comes from looking ahead}: latents that only encode the current board help little, and the gain requires both the privileged targets and the bottleneck. On \emph{memory puzzles}, a maze and a card-matching game that show the full board only on the first screen, carrying the latents across moves \textbf{raises success from $34\%$ to $72\%$}, and reinforcement learning \textbf{lifts the harder puzzles to $67\%$}. These results hold across five models from three families.

In summary, our \textbf{contributions} are: \textbf{(1)} \emph{privileged latent reasoning}, which distills the plan rollout of an exact reasoner into groups of latents that form a multi-step lookahead; \textbf{(2)} a \emph{latent bottleneck} that makes the latents necessary at no extra cost, together with evidence that latents are bypassed without it; and \textbf{(3)} a three-phase recipe of distillation, latent memory and reinforcement learning, evaluated on seven puzzle types and five models from three model families, with analyses showing that, with the same number of latents, the gains come from looking ahead.
\section{Related Work}
\label{sec:related}

\noindent
\textbf{Latent reasoning. } Writing out intermediate steps improves reasoning~\cite{wei2022chain}, and reinforcement learning and test-time scaling extend these chains to thousands of tokens~\cite{Guo_2025,muennighoff-etal-2025-s1}. Latent reasoning moves the steps into continuous space~\cite{zhu2025surveylatentreasoning}: pause tokens and Quiet-STaR add unwritten computation before an answer~\cite{goyal2024think,zelikman2024quietstar}, Coconut feeds the last hidden state back as the next input~\cite{hao2025training}, CODI distills a text chain into continuous steps~\cite{shen-etal-2025-codi}, and latent lookahead trains latents to anticipate future tokens~\cite{noci2026thinking}. Vision-language models reason with generated images~\cite{xu2026visual} or with latent visual tokens~\cite{yang2026machine,zhu2026leveraginglatentvisualreasoning}, yet such latents are largely ignored when the answer can be read from the input~\cite{viveiros2026whatsholdinglatentvisual}. For agents, latent steps carry reasoning across turns~\cite{jung2026adaptivelatentagenticreasoning,zou2026hybridreasoningagents} or connect a slow reasoner to a fast actor~\cite{li2026latentbridgecontinuousslowfast}; closest to ours, MIRAGE trains the latent slots of a mobile agent to predict features of the next screenshot~\cite{yang2026miragemobileagentsimplicit}, and LCDrive trains latent tokens to predict future states for driving~\cite{tan2026latent}. We adopt Coconut's hidden-state feedback, but supervise every group of latents with an exact board several moves ahead and add an attention bottleneck that makes the action depend on the latents, so the agent cannot ignore them and act from the image and text directly.

\vspace{1mm}

\noindent
\textbf{World models and privileged information. } Learned world models let agents plan or learn in imagination~\cite{ha2018world,NIPS2017_9e82757e,Schrittwieser_2020,hafner2024masteringdiversedomainsworld}, and recent work equips VLM agents with them: VAGEN and SPA train agents to describe the current state and predict the next one in text~\cite{wang2025vagen,chen-etal-2026-llm-agents-fail}, Imagine-then-Plan rolls out a world model before acting~\cite{liu-etal-2026-imagine}, Dwell learns a latent world model for reinforcement learning in imagination~\cite{li2026visionlanguageagentslearnlatent}, and other agents imagine outcomes as images or video features~\cite{ge2026trainimaginativeagent,assran2025vjepa2selfsupervisedvideo}. A separate line exploits information that exists only during training~\cite{VAPNIK2009544}, in three main ways: a privileged expert teaches a sensorimotor policy~\cite{pmlr-v100-chen20a}; critics and world models observe the true state~\cite{pinto2017asymmetricactorcriticimagebased,huang2025pigdreamer,lambrechts2026reinformeddreamerasymmetricworld}; or privileged or text-world teachers are distilled into language and multimodal agents~\cite{penaloza2026privileged,su2026selfdistillationselfpracticeprivilegedinformation,yang2024embodiedmultimodalagenttrained,bousselham2026vold}. \name{} brings the two lines together: the true state and an exact solver provide the targets of a multi-step world model, which is distilled into the agent's decision-time latents instead of being written out as text or used only to train a critic, so the agent reasons with this world model at the cost of only ten latents per move.
 
\section{\name{} : Privileged Latent Reasoning}
\label{sec:method}

\name{} turns a vision-language model into a visual agent that reasons in a short chain of continuous latent vectors and writes only its action. During training, a \emph{privileged reasoner}, an exact solver with access to the true game state, plays out the optimal plan, and the board after each planned move is distilled into one group of latents. A \emph{latent bottleneck} hides the image and text from the action, so everything the agent acts on must pass through this latent reasoning. Training has three phases (\cref{fig:method}): phase~1 distills the reasoner into the latents of single decisions (\cref{sec:latents,sec:distill,sec:bottleneck,sec:depth}); phase~2 uses the same reasoner on consecutive decisions and carries a \emph{latent memory} between them, for puzzles whose screen hides what the agent has already seen (\cref{sec:memory}); phase~3 removes the reasoner and trains the agent with reinforcement learning on its own play (\cref{sec:rl}).

\subsection{Visual Agents with a Privileged Reasoner}
\label{sec:setup}
 
An episode is a puzzle instance with engine state $s_t$ at move $t$. The agent observes a rendered screenshot $o_t$ and a text context $x_t$ with the rules of the puzzle, a legend for the rendering, the move counter and its last few actions with their outcomes. It outputs one action $a_t$, and the episode ends when the puzzle is solved or a move limit is reached. In the memory puzzles, the full board is shown only on the first screen and the agent must remember it when solving.
 
% During training, and only then, we have access to the engine and an exact solver (breadth-first search, A$^*$, or a closed form, depending on the puzzle). Together they form the privileged reasoner. From any state $s_t$ they give the symbolic board $b_t \in \{1,\dots,C\}^{H\times W}$, including cells that $o_t$ does not show; an optimal plan $a^*_{t,1}, a^*_{t,2},\dots$; the boards $b_{t,j}$ after the first $j$ planned moves ($b_{t,0}=b_t$; the solved board repeats once the plan ends); the distance to the goal $d^*_t$; and a flag $\delta_t$ for states from which the puzzle can no longer be solved. Following learning using privileged information~\cite{VAPNIK2009544,pmlr-v100-chen20a}, these signals exist only during training; the deployed policy $\pi_\theta(a_t \mid o_t, x_t)$ sees what a player sees.

During training, and only then, we have access to the engine and an exact solver (breadth-first search, A$^*$, or a closed form, depending on the puzzle). Together they form the privileged reasoner. From any state $s_t$ they give the symbolic board $b_t \in \{1,\dots,C\}^{H\times W}$, a grid that records for each cell one of $C$ cell types (e.g., wall, floor, box or player in Sokoban, the tile number in a sliding puzzle, on or off in Lights Out), including cells that $o_t$ does not show. They also give an optimal plan $a^*_{t,1}, a^*_{t,2},\dots$; the boards $b_{t,j}$ after the first $j$ planned moves ($b_{t,0}=b_t$; the solved board repeats once the plan ends); the distance to the goal $d^*_t$; and a flag $\delta_t$ for states from which the puzzle can no longer be solved. Following learning using privileged information~\cite{VAPNIK2009544,pmlr-v100-chen20a}, these signals exist only during training; the deployed policy $\pi_\theta(a_t \mid o_t, x_t)$ sees what a player sees.
 
\subsection{Reasoning in Latent Space}
\label{sec:latents}
 
The agent is a pretrained vision-language model~\cite{bai2025qwen3vltechnicalreport} fine-tuned with LoRA~\cite{hu2022lora}. Instead of generating reasoning tokens, it runs $N=(k{+}1)\,m$ latent steps after the prompt. Let $h_0$ be the final-layer hidden state at the last prompt position. At latent step $i=1,\dots,N$, the previous hidden state is mapped back to the input space and appended as the next input embedding:
\begin{equation}
  \begin{aligned}
  e_i &= \rho\,\frac{W h_{i-1} + c}{\operatorname{rms}(W h_{i-1} + c)} + u_{\sigma(i)},\\
  h_i &= F_\theta\big(e_i \mid o_t, x_t, e_{<i}\big),
  \end{aligned}
  \label{eq:latent}
\end{equation}
where $F_\theta$ is the decoder, $W$ and $c$ are initialized to the identity and zero, $\rho$ is the average root-mean-square norm of the token embeddings, and $u_{\sigma(i)}$ is a learned slot embedding that tells the model which latent it is computing, \ie, its group and its position within the group. As in Coconut~\cite{hao2025training}, the hidden state is fed back directly; the rescaling is needed because final-layer hidden states and input embeddings have very different norms. For models with a thinking mode, the latents replace the text between the thinking tags. The latents are followed by the prefix ``\texttt{Action:}'' and the move, \textbf{the only text the model writes}.

The latents form $k{+}1$ groups of $m$ consecutive vectors. Group~$0$ represents the current board and group~$j\ge 1$ the board after the $j$-th planned move, so $k$ is the number of moves the agent reasons ahead. We summarize group $j$ by the mean of its hidden states, $z_j = \frac{1}{m}\sum_{i=jm+1}^{(j+1)m} h_i$. Even at $k=0$, the agent still reasons with the $m$ latents of group~$0$.

\subsection{Distilling the Privileged Reasoner}
\label{sec:distill}

The reasoner's steps are the boards $b_{t,0},\dots,b_{t,k}$ along its optimal plan, each distilled into the latent group of the same index. Small heads read each group summary through a shared trunk $q_j = \operatorname{GELU}(A z_j + \beta)$ and predict the {\color{lboard}\emph{board}} $b_{t,j}$ cell by cell, the {\color{lmove}\emph{move}} $a^*_{t,j}$ that leads into it, and the {\color{ldist}\emph{distance}} to the goal $d^*_{t,j}=\max(d^*_t-j,0)$ as a class; a fourth head on $z_0$ predicts the {\color{ldead}\emph{dead-end}} flag $\delta_t$. One agent and one set of heads serve all puzzle types and board sizes: each puzzle type owns a disjoint range of cell classes and actions, and logits outside the current range are masked. Boards are padded to a common size for batching, and padded cells have no target, so the loss covers only real cells. The distillation loss is:
\begin{equation}
  \begin{aligned}
  \mathcal{L}_{\text{distill}} = \sum_{j=0}^{k} \Big(
    &{\color{lboard}\lambda_b \textstyle\sum_{c} \mathrm{CE}\big(\hat b_{j,c},\, b_{t,j}[c]\big)}
    + {\color{lmove}\lambda_a\, \mathrm{CE}\big(\hat a_{j},\, a^*_{t,j}\big)}\\
    &+ {\color{ldist}\lambda_d\, \mathrm{CE}\big(\hat d_{j},\, d^*_{t,j}\big)}\Big)
    + {\color{ldead}\lambda_\delta\, \mathrm{BCE}\big(\hat\delta,\, \delta_t\big)},
  \end{aligned}
  \label{eq:wm}
\end{equation}
where each term is averaged over its valid targets: the move term is omitted for $j=0$ and beyond the end of the plan, and at a dead end, where there is no correct move, only the current board and the dead-end flag are trained. The action is trained with the next-token cross-entropy $\mathcal{L}_{\text{act}} = -\log \pi_\theta(a^*_{t,1} \mid o_t, x_t)$ of the reasoner's first move, written after the latents, and the total loss is $\mathcal{L} = \mathcal{L}_{\text{act}} + \mathcal{L}_{\text{distill}}$ with $(\lambda_b,\lambda_a,\lambda_d,\lambda_\delta)=(1,0.5,0.2,0.2)$. In effect, the latents learn to simulate the puzzle along the optimal plan. Unlike a text world model~\cite{wang2025vagen}, the boards are never written out: the targets are exact, dense and free to obtain, and they cost nothing at test time, when the heads are removed.
 
% \paragraph{Training data.} All targets come from the engine and the solver. For each puzzle we play episodes that follow the solver's move, except that with probability $0.2$ a random legal move is executed instead while the label stays optimal, so the data also covers recovering from mistakes. A move that leads to a dead end is recorded with $\delta_t=1$ and ends the episode. Each decision is stored with its targets ($b_{t,0:K}$, $a^*_{t,1:K}$, $d^*_t$, $\delta_t$) and can be re-rendered from the seed and the action history. Training puzzles that match any test puzzle, up to the choice of target configuration, are removed (\cref{sec:exp}).

\vspace{1mm}

\noindent
\textbf{Training data.} All targets come from the engine and the solver. We play episodes that follow the solver, except that in $20\%$ of the moves a random legal move is executed while the label stays optimal, so the data also covers recovering from mistakes; a move into a dead end is labeled $\delta_t=1$ and ends the episode. Each move stores its targets ($b_{t,0:k}$, $a^*_{t,1:k}$, $d^*_t$, $\delta_t$) and is re-rendered from the seed and the action history. Training puzzles use separate seeds, and any training puzzle identical to a test puzzle is removed (\cref{sec:setup}).
 
% TODO (if run in time): DAgger round. Roll out the phase-2 agent on training puzzles, label every
% visited state with the solver, and add these rows to training \cite{pmlr-v15-ross11a}.
 
\subsection{Latent Bottleneck}
\label{sec:bottleneck}
 
Supervising the latents does not make the agent use them. With full attention, the action tokens can read the screenshot directly, and the latents become an optional side computation. We observed exactly this: \textbf{without a bottleneck, success was the same for every number of reasoning steps we tried}. Latent visual reasoning models show the same failure: their latents are largely ignored when the answer can be recovered from the input~\cite{viveiros2026whatsholdinglatentvisual}.
 
We therefore change only the attention mask of the action. With $P$ prompt positions, an action token at position $q$ attends to position $p$ only if $P \le p \le q$, that is, to the latents, the action prefix and the earlier tokens of the same action (an action can span several tokens), but not to the image or the text; the latents still attend to the full prompt. Since this holds at every layer, the action depends on $o_t$ and $x_t$ only through the latents' key-value states, which are trained to carry the reasoner's plan. The bottleneck is only a mask: it leaves the parameters and compute unchanged.
 
\subsection{Test-Time Reasoning Depth}
\label{sec:depth}

To let the agent trade compute for accuracy, we sample a depth $k' \sim \mathcal{U}\{0,\dots,k\}$ once per optimizer step and run and supervise only groups $0,\dots,k'$. At test time, $k'$ is a free budget. Groups beyond the trained depth $k$ have no slot embeddings of their own and reuse those of group $k$. \Cref{sec:inside} shows that accuracy grows with the depth up to and slightly beyond the trained depth.
 
\subsection{Latent Memory Across Moves}
\label{sec:memory}

The context $x_t$ lists previous actions, but not what earlier screens showed. In the memory puzzles this information is gone from $o_t$: a maze whose map is shown only on the first screen and afterwards only in a small window around the agent, or a card-matching game whose cards are shown face up once and then turned face down. Phase~2 adds a state that persists across moves.

\vspace{1mm}

\noindent
\textbf{Memory vectors.} We insert $M \le m$ memory vectors $\mathbf{M}_t \in \mathbb{R}^{M\times d}$ as input embeddings between the prompt and the latents. The first move uses a learned initial memory $\mathbf{M}_1$, and each move writes the next memory from its first $M$ latents,
\begin{equation}
  \mathbf{M}_{t+1}[r] = \psi_r\big(h^{(t)}_r\big), \qquad r=1,\dots,M,
  \label{eq:mem}
\end{equation}
where $\psi_r$ has the same form as the latent input map in \cref{eq:latent}, with its own parameters and slot embedding $r$. We use $M=2$, so the memory is written from all of group~$0$. The bottleneck also covers the memory: the action cannot attend to $\mathbf{M}_t$, so the memory acts only through the current latents.

The reasoner makes the memory necessary. Group~$0$ is trained to decode the \emph{full} board $b_t$, and in the memory puzzles this board contains information that is in neither $o_t$ nor $x_t$ (the hidden part of the maze, the identity of face-down cards). Its only source is $\mathbf{M}_t$, so minimizing $\mathcal{L}_{\text{distill}}$ requires reading the memory, and backpropagating through it requires earlier moves to write what later ones need.

\vspace{1mm}

\noindent
\textbf{Training on windows.} Phase~2 starts from the phase-1 agent and trains on all seven puzzle types (\cref{sec:setup}) with windows of up to $W{=}4$ consecutive moves from one episode. Within a window, the memory is carried from move to move, every move has the phase-1 losses, and gradients flow back through the memory (truncated backpropagation through time, as in recurrent memory transformers~\cite{bulatov2022recurrent}). Windows keep training affordable, but a window that starts mid-episode never sees the episode's first screen, which in the memory puzzles is the only one that shows the full layout. We therefore place the episode's first move in front of every such window as an \emph{anchor}: its memory is passed into the window and gradients flow back into it, but it has no loss of its own. The losses of the later moves thus teach the agent what to store at the start of the episode. At test time there are no windows, and the memory is carried through the whole episode.

\vspace{1mm}

\noindent
\textbf{Controls. } To separate the effect of carrying the memory from that of extra training, we train a control (\emph{No carry}) with the same architecture, data, windows, anchors and number of updates, in which every move starts from the learned initial memory $\mathbf{M}_1$. As a test-time diagnostic (\emph{Reset}), we also evaluate the phase-2 agent with its memory reset at every move.

\subsection{Learning From Its Own Play}
\label{sec:rl}

Phases~1 and~2 imitate the reasoner on states from the solver's episodes, perturbed by random moves, so the agent never learns from the consequences of its own moves. Phase~3 removes the reasoner and optimizes success directly with GRPO~\cite{shao2024deepseekmathpushinglimitsmathematical}. For each newly generated training puzzle, the agent plays $G{=}8$ episodes as at test time, carrying its memory and computing its latents deterministically, but sampling its actions. Episode $i$ receives $r_i=1$ if the puzzle is solved within the move limit and $r_i=0$ otherwise, and each of its moves receives the advantage $A_i = \big(r_i - \operatorname{mean}(r)\big) / \big(\operatorname{std}(r) + \epsilon\big)$; puzzles where all $G$ episodes get the same reward contribute no gradient. We maximize $\sum_t A_i \log \pi_\theta(a_t \mid o_t, x_t, \mathbf{M}_t)$ over the action tokens only, with one update per batch of rollouts, so the importance ratio is $1$ and clipping is inactive; we use no KL penalty. As in phase~2, each episode is recomputed in windows of four moves with gradients flowing through the memory. Because the bottleneck makes the action a function of the latents, the reward also trains the reasoning: the LoRA weights, the latent input map, the initial memory and its write map are all updated, while the decoding heads, which have no targets in this phase, stay fixed.
\section{Experiments and Results}
\label{sec:exp}

\subsection{Setup}
\label{sec:setup}

\noindent
\textbf{Tasks and evaluation. } We evaluate on seven puzzle families seen only as screenshots: Sokoban, the sliding puzzle ($3{\times}3$ and $4{\times}4$), Lights Out, Tower of Hanoi, mazes, and two memory puzzles of our own, a maze shown in full only on the first screen and a card-matching game whose cards are face up only once. The fully visible families are standard reasoning testbeds~\cite{estermann2024puzzles,stojanovski2026reasoning}: the sliding puzzle and Lights Out follow \emph{Fifteen} and \emph{Flip} from Simon Tatham's collection, on which PUZZLES is built~\cite{estermann2024puzzles}, and Sokoban levels are generated by reverse play~\cite{NIPS2017_9e82757e}. All are implemented with exact solvers and rendered as images. Test puzzles use seeds $1000$ to $1099$ in every set, so all methods play the same puzzles; training puzzles use seeds from $10^6$ on (phase~3 from $4{\cdot}10^6$), excluding any identical to a test puzzle. Besides unseen puzzles from the training distribution, we test on \emph{harder} sets with longer solutions (Sokoban, sliding puzzles, Tower of Hanoi with seven disks) or larger boards (Sokoban $7{\times}7$, Lights Out $6{\times}6$, mazes and memory mazes $11{\times}11$, $4{\times}4$ cards). The agent plays closed-loop until it solves the puzzle or reaches a move limit (20 to 160 moves). We report the success rate on 100 puzzles per set, averaged over three training seeds, and the reasoning cost per move; refer to Appendix~\ref{app:tasks} for task details and Appendix~\ref{app:results} for standard deviations.

\begin{table*}[t]
  \centering
  \setlength{\tabcolsep}{5pt}
  \renewcommand{\arraystretch}{0.92}
  \setlength{\aboverulesep}{0pt}
  \setlength{\belowrulesep}{0pt}
  \resizebox{\textwidth}{!}{%
  \begin{tabular}{@{}llcccccc@{}}
    \toprule
    \rule{0pt}{2.3ex}& & \multicolumn{2}{c}{Qwen3-VL-4B} & \multicolumn{2}{c}{Gemma~4 E4B} & \multicolumn{2}{c}{GLM-4.1V-9B} \\
    \cmidrule(lr){3-4} \cmidrule(lr){5-6} \cmidrule(lr){7-8}
    \rule{0pt}{2.3ex}Method & Reasoning per move (Qwen / Gemma / GLM) & Train & Harder & Train & Harder & Train & Harder \\
    \midrule
    \rowcolor{groupbg}\multicolumn{8}{c}{\textit{No training}} \\
    Base model, thinking (4k budget) & 4,026 / 3,578 / 3,891 tokens & 18.5 & 4.4 & 14.0 & 3.3 & 23.2 & 6.4 \\
    \rowcolor{groupbg}\multicolumn{8}{c}{\textit{No reasoning}} \\
    Action-only fine-tuning & none & 87.5 & 49.1 & 83.8 & 44.0 & 91.0 & 62.0 \\
    \rowcolor{groupbg}\multicolumn{8}{c}{\textit{Written reasoning}} \\
    Text world model~\cite{wang2025vagen,chen-etal-2026-llm-agents-fail} & 486 / 512 / 454 tokens & 86.5 & 32.1 & 83.3 & 27.7 & 90.2 & 49.9 \\
    Separate world model + policy~\cite{liu-etal-2026-imagine} & 524 / 548 / 506 tokens + a second model & 86.3 & 35.6 & 83.7 & 30.6 & 89.7 & 52.3 \\
    \rowcolor{groupbg}\multicolumn{8}{c}{\textit{Latent reasoning}} \\
    Coconut~\cite{hao2025training} & 10 latents & 88.2 & 51.7 & 85.2 & 46.4 & 90.8 & 64.0 \\
    Visual-feature latents~\cite{yang2026miragemobileagentsimplicit,li2026visionlanguageagentslearnlatent} & 10 latents & 88.8 & \underline{54.0} & 86.0 & \underline{49.7} & 91.3 & \underline{64.1} \\
    \rowcolor{groupbg}\multicolumn{8}{c}{\textit{Ablations of \name{}}} \\
    \name{} w/o privileged targets (action loss only) & 10 latents & 88.2 & 39.6 & 85.0 & 35.4 & 90.7 & 55.0 \\
    \name{} w/o bottleneck & 10 latents & 87.7 & 47.0 & 85.2 & 44.1 & 91.3 & 60.9 \\
    \name{} w/o lookahead (current board only, $k{=}0$) & 10 latents & 88.3 & 51.3 & 85.0 & 46.1 & 91.2 & 63.1 \\
    \rule[-0.8ex]{0pt}{0pt}\name{} (ours) & 10 latents & \textbf{89.3} & \textbf{59.6} & \textbf{86.2} & \textbf{54.9} & \textbf{91.8} & \textbf{68.0} \\
    \bottomrule
  \end{tabular}}
  \caption{\textbf{Reasoning in latents vs.\ in words.} Success rate (\%) on unseen puzzles from the training distribution (Train, 6 sets) and on harder puzzles with longer solutions or larger boards (Harder, 7 sets), averaged over sets and three training seeds. All trained methods share the data, backbone and LoRA. Written reasoning is measured in generated tokens per move; the separate world model also runs a second model at every move. The best result is in bold, the best alternative to \name{} underlined. Per-set results are in Appendix~\ref{app:results}.}
  \label{tab:comparison}
  \vspace{-1em}
\end{table*}

\vspace{1mm}
 
\noindent
\textbf{Models and training. } Our main agent is Qwen3-VL-4B~\cite{bai2025qwen3vltechnicalreport}. To test generality, we also train Qwen2.5-VL-3B~\cite{bai2025qwen25vltechnicalreport}, Qwen3.5-4B~\cite{qwen3.5}, Gemma~4 E4B~\cite{gemmateam2026gemma4} and GLM-4.1V-9B~\cite{vteam2026glm45vglm41vthinkingversatilemultimodal}, covering three model families from 3B to 9B parameters. We fine-tune the language model with LoRA~\cite{hu2022lora} (rank $64$) and AdamW~\cite{loshchilov2019decoupledweightdecayregularization}, and keep the vision encoder frozen. \name{} uses $k{=}4$ lookahead steps with $m{=}2$ latents per group, plus one group for the current board, i.e., $(k{+}1)\,m=10$ latents per move. Phase~1 trains for two epochs on 74k solver moves from the five fully visible families (about 4.6k steps at batch size 32, learning rate $2{\cdot}10^{-4}$); in 20\% of the moves the executed move is random, so the data also covers recovering from mistakes. Phase~2 starts from phase~1 and trains for one epoch on 98k moves from all seven families, grouped into 28k windows of up to four consecutive moves (about 0.9k steps at batch size 32 windows, learning rate $10^{-4}$). Phase~3 starts from phase~2 and runs GRPO~\cite{shao2024deepseekmathpushinglimitsmathematical} for 60 iterations, each playing 32 newly generated puzzles 8 times at temperature $1$ (15.4k episodes in total), with reward 1 for solving the puzzle and 0 otherwise (learning rate $5{\cdot}10^{-6}$). Each model is trained with seeds $17$, $137$ and $1009$. Training uses six RTX 6000 Ada GPUs (48\,GB), about $62$ GPU-hours per seed for the 4B agent; refer to Appendix~\ref{app:impl} for all hyperparameters.

\vspace{1mm}

\noindent
\textbf{Baselines. } All baselines use the same data, backbone and LoRA as \name{} and differ only in how the agent reasons before acting. \emph{Action-only} fine-tuning predicts the solver's move directly. Two baselines reason in text: a \emph{text world model} writes the current board and the next planned moves with their boards before acting, as in VAGEN and SPA~\cite{wang2025vagen,chen-etal-2026-llm-agents-fail}, and a \emph{separate world model} writes the same text for a second policy model that acts on it, in the spirit of imagine-then-plan agents~\cite{liu-etal-2026-imagine}. Three baselines reason in $10$ latents per move, like \name{}: latents trained only by the action loss, akin to pause tokens~\cite{goyal2024think}; Coconut~\cite{hao2025training}, which replaces the written reasoning with latents stage by stage; and \emph{visual-feature latents}, which keep our bottleneck but predict the vision encoder's features of future screens instead of exact boards, following MIRAGE and Dwell~\cite{yang2026miragemobileagentsimplicit,li2026visionlanguageagentslearnlatent}. See Appendix~\ref{app:baselines} for their implementation details. 

\begin{figure*}[t]
  \centering
  \includegraphics[width=0.75\textwidth]{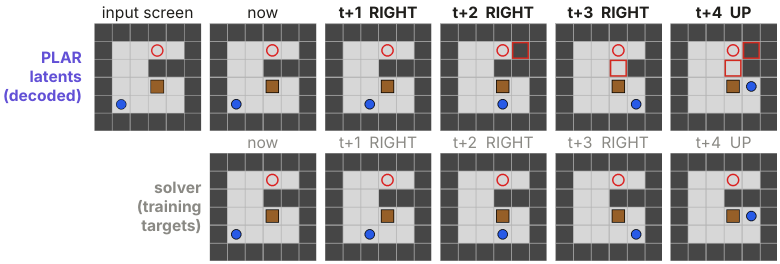}
  \caption{\textbf{Reading the latent plan.} An unseen long Sokoban puzzle that \name{} solves while action-only fine-tuning and the text world model fail. Top: boards and moves decoded from each latent group by the training-time heads, which are not used to act; red frames mark cells differing from the solver's plan (bottom). The decoded moves match the solver's next four, and the action follows the first.}
  \label{fig:plan}
  \vspace{-1em}
\end{figure*}

\begin{figure}[t]
  \centering
  \includegraphics[width=0.85\linewidth]{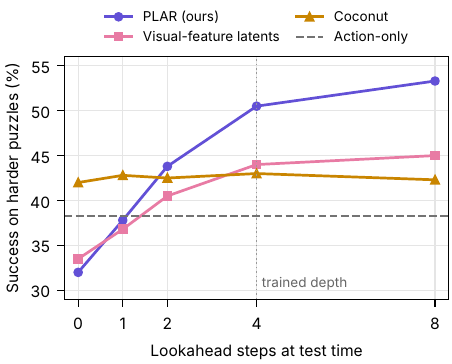}
  \caption{\textbf{Thinking longer at test time.} Qwen3-VL-4B trained with four lookahead steps and run with fewer or more at test time; success on the four longest-horizon harder sets. Only latents that are supervised with the future and cannot be bypassed turn extra steps into accuracy. Gemma~4 and GLM-4.1V are in Appendix~\ref{app:latents}.}
  \label{fig:depth}
  \vspace{-1em}
\end{figure}
 
\subsection{Thinking in Latents, Not in Words}
\label{sec:comparison}

\noindent
\textbf{\name{} is the best way to think before acting. } On puzzles like those seen in training, all trained methods are within a few points of each other: the training data is fit equally well with or without reasoning, and the differences appear on the harder puzzles, which measure whether the agent learned to plan or only to imitate (\cref{tab:comparison}). There, \textbf{\name{} improves over action-only fine-tuning by 6 to 11 points and over the strongest alternative by 4 to 6 points, winning in every family and on every harder set except one tie at the ceiling}; its gain over action-only fine-tuning holds for all five models we train (\cref{tab:phases}). Thinking without training is no substitute: with almost 4k thinking tokens per move, the untrained base models solve only 3 to 6\% of the harder puzzles, \textbf{less than a tenth of what \name{} reaches with ten latents}, and larger budgets change little (see Appendix~\ref{app:budget}).

\vspace{1mm}

\noindent
\textbf{Writing the lookahead out hurts. } The text world model is trained on exactly the boards and plans that supervise our latents, yet it \textbf{falls below action-only fine-tuning in every family}, while generating about $50{\times}$ more reasoning per move; moving the written prediction into a separate world model recovers only a few points. We attribute this to compounding errors: written boards grow with the board size, and one wrong cell early in the text misleads the rest of the plan and the action conditioned on it, whereas the latents carry the same lookahead in ten positions and are \textbf{never committed to a symbol}.

\vspace{1mm}

\noindent
\textbf{Privileged targets, the bottleneck and the lookahead are all necessary. } Removing any one of them erases most of the gain. Without privileged targets, the bottleneck forces the action through vectors that were never taught to hold anything useful, and the agent falls below action-only fine-tuning. Without the bottleneck, \textbf{the answer reads the screenshot directly and bypasses the latents}; Coconut, whose answer also sees the input, stays close to action-only for the same reason, and its accuracy does not change with the number of latent steps (\cref{sec:inside}). Without lookahead, ten latents that describe only the current board are barely better than none. Latents that predict visual features of future screens keep the bottleneck and the lookahead and are the strongest alternative, which confirms that supervising latents with the future helps; the remaining gap to \name{}, largest on the $11{\times}11$ mazes, shows that \textbf{exact boards from the privileged reasoner are better targets than pooled image features}, which blur the cell-level details a plan depends on. The ranking is identical in all three families, with the smallest margins for GLM-4.1V, the strongest base model and closest to the ceiling.
 
\subsection{Inside the Latent Lookahead}
\label{sec:inside}
 
\noindent
\textbf{Lookahead, not latent count. } \name{} gives the agent ten extra positions per move, so its gains could come from the extra computation rather than from what the latents imagine. We separate the two by keeping ten latents per move and changing only how far they look ahead; refer to Appendix~\ref{app:latents} for the full results with other numbers of latents.  Moving them from the current board to four future boards adds 5 to 9 points on the harder puzzles in all three families, whereas spending all ten on the current board is barely better than no latents at all. The number of latents tells the opposite story: doubling the latents per step from two to four adds less than a point, and \textbf{five latents that look ahead outperform ten that do not} in every family, by 3 to 6 points. The benefit therefore comes from \textbf{what the latents are trained to predict, not from how many there are}. Deep lookahead with one latent per step helps the longest puzzles but hurts the largest boards, where one vector must hold a whole board; four steps of two latents balance both.

\begin{table*}[t]
  \centering
  \setlength{\tabcolsep}{5pt}
  \renewcommand{\arraystretch}{1}
  \setlength{\aboverulesep}{0pt}
  \setlength{\belowrulesep}{0pt}
  \newcommand{\ours}[1]{\cellcolor{oursbg}#1}
  \newcommand{\mem}[2]{\cellcolor{membg}#1\,{\scriptsize\textcolor{memgain}{+#2}}}
  \resizebox{0.9\textwidth}{!}{%
  \begin{tabular}{lccccccccccccc}
    \toprule
    \rowcolor{groupbg}\rule{0pt}{2.3ex}& \multicolumn{5}{c}{\textit{Harder puzzles (7 sets)}} & \multicolumn{7}{c}{\textit{Memory puzzles (4 sets)}} \\
    \rule{0pt}{2.3ex}& \multicolumn{2}{c}{Action-only} & \multicolumn{3}{c}{\name{}} & \multicolumn{2}{c}{Action-only} & \multicolumn{5}{c}{\name{}} \\
    \cmidrule(lr){2-3} \cmidrule(lr){4-6} \cmidrule(lr){7-8} \cmidrule(l){9-13}
    Model & FT & + RL & Phase 1 & Phase 2 & \ours{Phase 3} & FT & + RL & Phase 1 & No carry & Reset & \cellcolor{membg}Phase 2 & \ours{Phase 3} \\
    \midrule
    Qwen3-VL-4B & 49.1 & 52.9 & 59.6 & 60.1 & \ours{\textbf{66.7}} & 15.5 & 21.0 & 16.0 & 34.3 & 32.0 & \mem{71.5}{37.2} & \ours{\textbf{75.8}} \\
    Gemma~4 E4B & 44.0 & 47.9 & 54.9 & 55.4 & \ours{\textbf{63.4}} & 12.3 & 18.5 & 13.0 & 30.3 & 31.0 & \mem{67.3}{37.0} & \ours{\textbf{71.3}} \\
    GLM-4.1V-9B & 62.0 & 64.1 & 68.0 & 68.6 & \ours{\textbf{72.4}} & 20.8 & 25.7 & 21.3 & 41.5 & 37.5 & \mem{79.0}{37.5} & \ours{\textbf{81.5}} \\
    Qwen2.5-VL-3B & 36.0 & 39.9 & 47.3 & 48.0 & \ours{\textbf{57.3}} & 8.3 & 15.5 & 9.5 & 24.3 & 24.0 & \mem{60.0}{35.7} & \ours{\textbf{66.3}} \\
    \rule[-0.8ex]{0pt}{0pt}Qwen3.5-4B & 51.6 & 54.9 & 61.1 & 61.7 & \ours{\textbf{67.4}} & 17.0 & 22.5 & 17.5 & 36.5 & 33.3 & \mem{74.0}{37.5} & \ours{\textbf{77.5}} \\
    \bottomrule
  \end{tabular}}
  % \caption{\textbf{Memory and learning from play across five models.} Success rate (\%), averaged over sets and three training seeds. FT: fine-tuning on the solver's actions; + RL: followed by the same GRPO as phase~3. \name{} phase~1: distillation, without memory; phase~2: latent memory carried across moves; phase~3: GRPO on the agent's own play. FT and phase~1 are trained on fully visible puzzles only. The two memory controls differ from phase~2 in one respect each: \emph{No carry} has the same training data and updates but resets the memory at every move, in training and at test time, and \emph{Reset} is the phase-2 model with its memory reset at every move at test time only. Green: gain of phase~2 over \emph{No carry}, i.e., the effect of carrying the memory. Memory puzzles: memory maze and memory cards, at the training size and larger. Per-set results and standard deviations are in Appendix~\ref{app:results}.}
  \caption{\textbf{Memory and learning from play across five models.} Success rate (\%), averaged over sets and three training seeds. FT: fine-tuning on solver actions; + RL: followed by phase-3 GRPO. FT and phase~1 see only fully visible puzzles and have no memory. \emph{No carry}: phase-2 training with the memory reset at every move; \emph{Reset}: the phase-2 model with its memory reset at test time; green: gain over \emph{No carry}. Memory puzzles include boards larger than in training. Standard deviations in Appendix~\ref{app:results}.}
  \vspace{-1em}
  \label{tab:phases}
\end{table*}

\vspace{1mm}
 
\noindent
\textbf{Thinking longer at test time. } Because the lookahead is a sequence of groups, \textbf{the number of groups is a knob that can be turned at test time} (\cref{fig:depth}). Accuracy grows steadily with the number of groups up to the trained depth and slightly beyond it, and, as the full sweep in Appendix~\ref{app:latents} shows, models trained with deeper lookahead keep improving up to their own depth. The two latent baselines behave differently. Coconut shows little benefit from additional depth, consistent with its answer reading the screenshot directly and largely bypassing the latents, \textbf{which our bottleneck prevents}. Latents that predict future screen features do improve with depth, but about half as steeply as \name{}, consistent with \cref{sec:comparison}: imagining the future helps, and imagining it exactly helps more. Without any lookahead group, \name{} falls below action-only fine-tuning, because the bottleneck leaves the action only the two latents that describe the current board; \textbf{its accuracy is produced by the lookahead, not by fine-tuning alone.}

\vspace{1mm}
 
\noindent
\textbf{What the latents encode. } To see what the latents hold, we decode every group with the training-time heads during closed-loop play. In the example of \cref{fig:plan}, the decoded moves reproduce the solver's plan, the decoded current board is exact, and the few errors are walls far from the box in later steps; in this example the decoded moves remain correct even beyond the trained depth (Appendix~\ref{app:latents}). Over many episodes, the action equals the first move of the decoded latent plan in more than 92\% of the decisions on every puzzle, in and out of the training distribution, for Qwen3-VL-4B: \textbf{the agent acts on its latent plan}. On the harder puzzles, the decoded boards are less often exact and the planned move is less often optimal, while the action still follows it. \textbf{Failures can therefore arise from both errors in the latent plan and occasional deviations from it; learning from the agent's own play reduces these deviations} (refer to \cref{sec:memory-rl}).
 
\begin{figure}[t]
  \centering
  \includegraphics[width=0.9\linewidth]{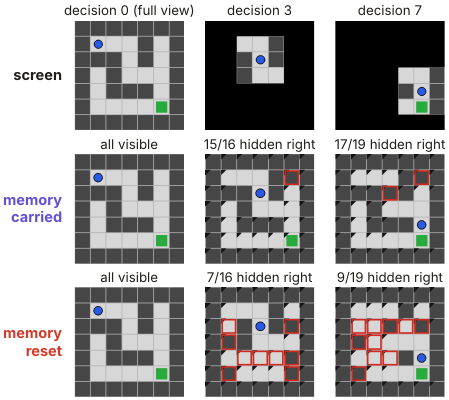}
  % \caption{\textbf{What the latent memory keeps.} An unseen memory maze from the qualitative evaluation set, shown in full only at decision 0. Rows 2 and 3: the board decoded from the latents with the memory carried and with the memory reset on the same screens; dark corners mark cells hidden on the screen, red frames mark wrong cells. With memory the agent reaches the goal in 8 moves; after a reset it fails. Full episode in Appendix~\ref{app:qual}.}
  \caption{\textbf{What the latent memory keeps.} An unseen memory maze, shown in full only on the first screen. Rows 2 and 3: the board decoded from the latents on the same screens, with the memory carried and reset; dark corners mark hidden cells, red frames wrong ones. With memory the agent reaches the goal in 8 moves; after a reset it fails. Full episode in Appendix~\ref{app:qual}.}
  \label{fig:memory}
  \vspace{-1em}
\end{figure}
 
\subsection{Remembering and Improving Through Play}
\label{sec:memory-rl}

% \noindent
% \textbf{Latent memory across moves. } In the memory puzzles, the full maze or all card faces are shown only on the first screen, so an agent that reasons only about the current screen cannot solve them. Here \textbf{lookahead alone does not help}: phase~1, trained like action-only fine-tuning on fully visible puzzles only, performs on par with it. Carrying a few latents across moves \textbf{roughly doubles success on the memory puzzles in every model} compared with \emph{No carry}, which has the same training as phase~2 but resets the memory at every move (\cref{tab:phases}), even on boards larger than any seen in training. \emph{No carry} improves over phase~1 only because it trains on memory puzzles, and \emph{Reset}, the phase-2 agent with its memory reset at test time only, drops back to the \emph{No carry} level: \textbf{the agent relies on what it carried over}, not on cues left on the screen. \cref{fig:memory} shows what is carried: with memory, the decoded board keeps the hidden walls nearly intact for the whole episode, whereas after a reset about half of the hidden cells are wrong and the agent wanders. Unlike the gains of phase~1, which shrink for stronger models, the memory gain is uniform across all five models, because without memory the information is simply not on the screen. Adding the memory leaves the fully visible puzzles unaffected.

\noindent
\textbf{Latent memory across moves.} In the memory puzzles, the full maze or all card faces are shown only on the first screen, so an agent that reasons only about the current screen cannot solve them. Here \textbf{lookahead alone does not help}: phase~1, trained like action-only fine-tuning on fully visible puzzles only, performs on par with it. Carrying a few latents across moves \textbf{roughly doubles success on the memory puzzles in every model} compared with \emph{No carry}, which has the same training as phase~2 but resets the memory at every move (\cref{tab:phases}), even on boards larger than any seen in training. \emph{No carry} improves over phase~1 only because it trains on memory puzzles, and \emph{Reset}, the phase-2 agent with its memory reset at test time only, drops back to the \emph{No carry} level: \textbf{the agent relies on what it carried over}, not on cues left on the screen. \cref{fig:memory} shows what is carried: with memory, the decoded board keeps the hidden walls nearly intact, whereas after a reset about half of the hidden cells are wrong and the agent wanders. Unlike the gains of phase~1, which shrink for stronger models, the memory gain is uniform across all five models, since without memory the information is not on the screen. Fully visible puzzles are unaffected.

\vspace{1mm}

\noindent
\textbf{Learning from its own play. } Phase~3 removes the privileged reasoner and trains the agent only on whether it solves new puzzles. This improves the harder puzzles in all five models, and no test set gets worse. The same reinforcement learning helps action-only fine-tuning about half as much, and on the memory puzzles adds only 5 to 7 points to it, far below what the latent memory gives: \textbf{the latent plan and memory are what reinforcement learning builds on}. Reading the latents again shows how. After reinforcement learning, the planned move is optimal as often as before, but the action departs from the latent plan in about half as many moves, 3.4\% instead of 6.4\% on the harder puzzles for Qwen3-VL-4B. Reinforcement learning does not improve the plan; \textbf{it teaches the agent to act on it}, which matters most on long puzzles where a single move against the plan can lead to a dead end, as the example before and after reinforcement learning in Appendix~\ref{app:qual} shows.

\section{Conclusion}
\label{sec:conclusion}

We introduced \name{}, which distills a privileged reasoner, the engine and an exact solver, into a short chain of latents that a visual agent runs before every move, with a bottleneck that makes the action depend on them. Across five models from three families, \name{} improves over action-only fine-tuning by 6 to 11 points on harder puzzles and beats written lookahead and other latent methods, using ten latents per move instead of about 500 tokens. The gain comes from what the latents predict, not their number. Carried across moves, the latents become a memory that raises success on hidden-information puzzles from $34\%$ to $72\%$, and reinforcement learning on the agent's own play lifts the harder puzzles to $67\%$. More broadly, distilling privileged knowledge of the future into latents is cheaper and more robust than writing it out. We discuss limitations and future directions in Appendix~\ref{app:limitations}.

\section*{LLM Usage Statement}
LLMs and AI tools were used to assist with preparing this paper, with reasoning effort set to \texttt{high} for both models. GPT 6.1 Sol~\cite{openai2026gpt61sol} was used to edit and refine author-written text, related-work discussions and citations, and author-produced material concerning experimental design, execution, and analysis. Claude Opus 5.5~\cite{anthropic2026claudeopus55} performed multi-step coding and implementation tasks autonomously, with limited step-by-step human direction. Some figures and visual materials were generated with AI assistance and subsequently reviewed, edited, or approved by the authors. The manuscript, or substantial portions of it, was shared with OpenAI (GPT 6.1 Sol) and Anthropic (Claude Opus 5.5) to obtain reviewer-style feedback. No LLMs or AI tools were used for dataset creation, synthetic data generation, or annotation, or to develop research ideas, hypotheses, claims, or conclusions. The authors take full responsibility for all submitted content, regardless of any LLM or AI-tool use.

{
    \small
    \bibliographystyle{ieeenat_fullname}
    \bibliography{main}
}

% Appendices continue directly after the references (no second title, no page break, no page-number reset)
% arXiv version of the appendix wrapper (sec/X_suppl.tex is the CVPR one): the appendices follow the
% references in the same document, without a second title, a page break or a page-number reset.
 
\appendix
 
\section{Puzzles and Evaluation}
\label{app:tasks}

\begin{table*}[t]
  \centering
  \small
  \setlength{\tabcolsep}{5pt}
  \begin{tabular}{@{}lp{3.6cm}p{4.4cm}p{4.6cm}c@{}}
    \toprule
    Type & Action format & Board cell classes & Exact solver & Dead ends \\
    \midrule
    Sokoban & \texttt{UP}, \texttt{DOWN}, \texttt{LEFT}, \texttt{RIGHT} & floor, wall, target, box, box on target, player, player on target & breadth-first search & yes \\
    Sliding puzzle & \texttt{MOVE} $n$ (tile next to the empty cell) & tile number, empty & BFS distance table ($3{\times}3$), A$^*$ with Manhattan distance ($4{\times}4$) & no \\
    Lights Out & \texttt{PRESS} $r$ $c$ & off, on & minimum presses by elimination over GF(2) & no \\
    Tower of Hanoi & \texttt{MOVE} $a$ $b$ (peg to peg) & empty, disk size (pegs as columns) & BFS distance table over all positions & no \\
    Maze & \texttt{UP}, \texttt{DOWN}, \texttt{LEFT}, \texttt{RIGHT} & floor, wall, goal, agent & breadth-first search from the goal & no \\
    Memory maze & as maze & as maze & as maze & no \\
    Memory cards & \texttt{FLIP} $r$ $c$ & matched, letter of each card in play & closed form (two flips per pair) & no \\
    \bottomrule
  \end{tabular}
  \caption{\textbf{Puzzle types.} Boards are encoded as grids of cell classes, the targets of the board heads; the memory cards board also records the letters of face-down cards, which the screen hides. Only Sokoban has states from which the puzzle can no longer be solved.}
  \label{tab:app-types}
\end{table*}

\begin{figure*}[t]
  \centering
  \includegraphics[width=0.95\textwidth]{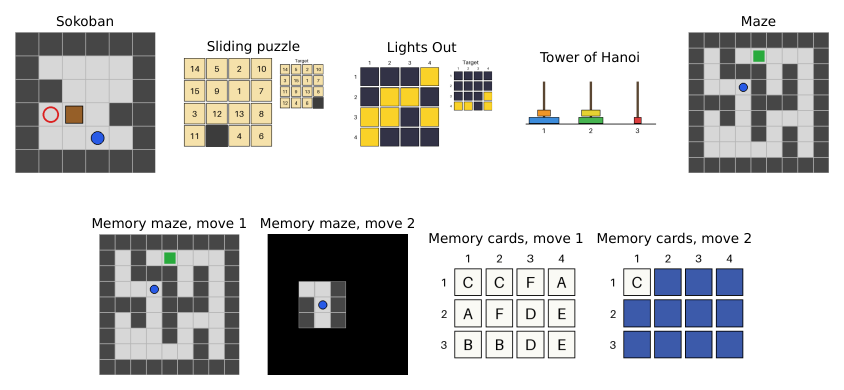}
  \caption{\textbf{Example screens.} One unseen puzzle of each type as the agent sees it. Half of the sliding puzzle and Lights Out levels show a random target arrangement next to the board instead of the standard goal. In the memory puzzles, the first screen shows everything; from the second move on, the maze is hidden except around the agent and the cards are face down.}
  \label{fig:app-puzzles}
\end{figure*}

\paragraph{Puzzle types.} We use seven puzzle types, all implemented from scratch (based on \citet{NIPS2017_9e82757e, estermann2024puzzles}) with an engine that renders the board as an image, applies actions and reports whether the puzzle is solved, and an exact solver that returns the distance to the goal and an optimal plan from any state (\cref{tab:app-types}, \cref{fig:app-puzzles}). In \textbf{\emph{Sokoban}}, the agent pushes a box onto a target in a walled room; a box pushed into a corner or against a wall away from the target can no longer reach it, which makes the puzzle unsolvable (a dead end). In the \textbf{\emph{sliding puzzle}} ($3{\times}3$ or $4{\times}4$), numbered tiles slide into the one empty cell until they match the goal arrangement. In \textbf{\emph{Lights Out}}, pressing a cell toggles it and its four neighbors, and the goal is to turn every light off. In the \textbf{\emph{Tower of Hanoi}}, the agent moves one disk at a time between three pegs, never placing a disk on a smaller one, until all disks are on the third peg; levels start from a random legal position rather than the standard one. In the \textbf{\emph{maze}}, the agent walks from its position to a goal cell. The two memory puzzles hide information after the first screen: the \textbf{\emph{memory maze}} is a maze whose full map is shown only on the first screen, after which only the $3{\times}3$ cells around the agent are visible, and in the \textbf{\emph{memory cards} }game every card is shown face up on the first screen and then turned face down; flipping two matching cards keeps them face up, and a mismatched pair is shown once and turned back down at the next flip. With perfect memory, every pair takes exactly two flips.

\paragraph{Generation.} Every level is generated from a seed. Sokoban levels are generated by reverse play~\cite{NIPS2017_9e82757e}: starting from the solved room, the player walks randomly and pulls the box behind it with probability $0.7$. Sliding puzzles and Lights Out levels are scrambled from the goal with random moves or presses, Tower of Hanoi levels draw a random legal position, mazes are carved by randomized depth-first search with $10\%$ of the remaining inner walls removed so that several routes exist, and the cards are shuffled. Each generator rejects levels whose optimal solution falls outside the range of the set. For half of the sliding puzzle and Lights Out levels, the goal is a random arrangement shown as a smaller \emph{Target} picture next to the board, so that the agent cannot memorize one goal.

\paragraph{Test sets.} \Cref{tab:app-sets} lists every set. The training-distribution sets use the training generators at the test seeds. The harder sets need longer solutions or larger boards than any training level. The memory sets include boards larger than in training. The three reasoning-budget sets are smaller standard configurations used for the preliminary study of \cref{fig:teaser} (Appendix~\ref{app:budget}).

\begin{table*}[t]
  \centering
  \small
  \setlength{\tabcolsep}{6pt}
  \begin{tabular}{@{}lllcc@{}}
    \toprule
    Set & Puzzle & Board & Optimal moves & Move limit \\
    \midrule
    \rowcolor{groupbg}\multicolumn{5}{c}{\textit{Training distribution (seen sizes, unseen puzzles)}} \\
    \texttt{sokoban\_train} & Sokoban & $6{\times}6$, 1 box, 2 inner walls & 2 to 10 & 30 \\
    \texttt{sliding3\_train} & Sliding puzzle & $3{\times}3$ & 2 to 14 & 30 \\
    \texttt{sliding4\_train} & Sliding puzzle & $4{\times}4$ & 2 to 12 & 30 \\
    \texttt{lightsout\_train} & Lights Out & $3{\times}3$ to $5{\times}5$ & 1 to 6 & 20 \\
    \texttt{hanoi\_train} & Tower of Hanoi & 4 to 6 disks & 2 to 30 & 50 \\
    \texttt{maze\_train} & Maze & $7{\times}7$, $9{\times}9$ & at least 4 & 40 \\
    \midrule
    \rowcolor{groupbg}\multicolumn{5}{c}{\textit{Harder (longer solutions or larger boards)}} \\
    \texttt{sokoban\_long} & Sokoban & $6{\times}6$, 1 box, 2 inner walls & 11 to 18 & 40 \\
    \texttt{sokoban7} & Sokoban & $7{\times}7$, 1 box, 3 inner walls & 2 to 10 & 30 \\
    \texttt{sliding3\_long} & Sliding puzzle & $3{\times}3$ & 15 to 20 & 40 \\
    \texttt{sliding4\_long} & Sliding puzzle & $4{\times}4$ & 13 to 16 & 40 \\
    \texttt{lightsout6} & Lights Out & $6{\times}6$ & 2 to 6 & 20 \\
    \texttt{hanoi\_long} & Tower of Hanoi & 7 disks & 31 to 127 & 160 \\
    \texttt{maze\_big} & Maze & $11{\times}11$ & at least 8 & 60 \\
    \midrule
    \rowcolor{groupbg}\multicolumn{5}{c}{\textit{Memory}} \\
    \texttt{mazemem\_train} & Memory maze & $7{\times}7$, $9{\times}9$, view radius 1 & at least 4 & 40 \\
    \texttt{mazemem\_big} & Memory maze & $11{\times}11$, view radius 1 & at least 8 & 60 \\
    \texttt{cards\_train} & Memory cards & $2{\times}3$, $2{\times}4$, $3{\times}4$ & 6 to 12 & 30 \\
    \texttt{cards\_big} & Memory cards & $4{\times}4$ & 16 & 40 \\
    \midrule
    \rowcolor{groupbg}\multicolumn{5}{c}{\textit{Reasoning-budget study (\subfigref{fig:teaser}{a})}} \\
    \texttt{sokoban} & Sokoban & $6{\times}6$, 1 box, 2 inner walls & at least 6 & 30 \\
    \texttt{sliding} & Sliding puzzle & $3{\times}3$ & at least 6 & 30 \\
    \texttt{lightsout} & Lights Out & $4{\times}4$ & at least 3 & 20 \\
    \bottomrule
  \end{tabular}
  \caption{\textbf{Evaluation sets.} Each set has 100 puzzles (30 for the reasoning-budget study). Harder sets are never trained on; the training-distribution and memory sets at the training size use the training generators at seeds that are excluded from training.}
  \label{tab:app-sets}
\end{table*}

\paragraph{Observation and actions.} At every move the agent receives the screenshot and a text prompt with the name and rules of the puzzle, a legend for the rendering, the move counter, its last ten actions with whether each was valid, and the result of its last action (\cref{fig:app-prompt}). It must end its reply with \texttt{Action: <action>}. An invalid or unparsable action counts as a move and leaves the board unchanged. The episode ends when the puzzle is solved or the move limit of the set is reached; a Sokoban dead end does not end it, and the agent is not told about it.

\begin{figure}[t]
  \centering
  \footnotesize
  \fbox{\begin{minipage}{0.94\columnwidth}
  \ttfamily\raggedright
  You are playing Sokoban.\\
  Push every box onto a target. You can move UP, DOWN, LEFT or RIGHT. Walking into a box pushes it one cell if the cell behind it is free. You cannot pull boxes, push two boxes at once, or walk through walls. A box pushed into a corner can never be moved out again.\\[3pt]
  The current board is shown in the image.\\
  Image legend: dark gray = wall, light gray = floor, red ring = target, brown square = box, green square = box already on a target, blue circle = you.\\[3pt]
  Step 1 of at most 30.\\
  This is your first action.\\[3pt]
  Choose exactly one action: one of UP, DOWN, LEFT, RIGHT.\\
  End your reply with a final line of the form 'Action: <action>'.
  \end{minipage}}
  \caption{\textbf{Text prompt} for the first move of a Sokoban level. From the second move on, the line \texttt{This is your first action.} is replaced by the last ten actions, each marked \texttt{ok} or \texttt{invalid}, and the result of the last action. The same prompt is used for every method, including the untrained models.}
  \label{fig:app-prompt}
\end{figure}

\paragraph{Seeds and leakage.} The test puzzles of every set use seeds $1000$ to $1099$, so all models and methods play exactly the same puzzles. Seeds $1000$ to $1199$ and $2000$ to $2199$ are reserved for evaluation and development. Training puzzles for phases~1 and~2 use seeds from $10^6$ on, and phase-3 puzzles seeds from $4{\cdot}10^6$ on. A training puzzle is removed if its initial board equals the initial board of any reserved puzzle of the same type, under any of the configurations, where two sliding puzzles or Lights Out levels with different target pictures count as equal if they need the same moves. For validation during training, puzzles whose hash is divisible by $50$ are held out.

\paragraph{Metrics.} An episode is successful if the puzzle is solved within the move limit. We report the success rate over the 100 puzzles of a set and average it over sets and over the three training seeds. The reasoning cost per move is the number of latents for latent methods, and the mean number of generated reasoning tokens per move, excluding the action, for methods that reason in text. Trained agents decode the action greedily. The untrained models in \cref{tab:comparison} play the same 100 puzzles per set with their default sampling settings (Appendix~\ref{app:baselines}).
\section{Implementation Details}
\label{app:impl}

\paragraph{Latent steps.} The latent input map of \cref{eq:latent} is a linear map initialized to the identity, followed by rescaling to the average root-mean-square norm $\rho$ of the token embeddings (for Gemma~4, which scales its embeddings, $\rho$ includes that scale), plus a learned slot embedding $u_{\sigma(i)}$. Latent $i=1,\dots,N$ belongs to group $\lfloor (i-1)/m \rfloor$ and has position $(i-1) \bmod m$ within it; with $(k{+}1)\,m$ slot embeddings for the trained depth $k$, latent $i$ uses slot $\sigma(i) = \min(\lfloor (i-1)/m \rfloor, k)\,m + ((i-1) \bmod m)$, so groups beyond the trained depth reuse the slots of group $k$. For thinking models, the latents are placed between the model's own thinking tags, and the closing tag is followed by \texttt{Action:} (\cref{tab:app-models}).

\paragraph{Training-time heads.} The heads read each group as the mean of its $m$ latent outputs. A shared trunk (a linear layer of width $1024$ with GELU) feeds four linear outputs: the board, as a grid of up to $11{\times}11$ cells with $46$ cell classes across all puzzle types; the move, over $101$ actions across all types; the distance to the goal, as $64$ classes (distances of $63$ or more share the last class); and the dead-end flag, read from group~$0$ only. Classes and actions of other puzzle types are masked, and padded cells have no target. The heads are discarded after training.

\paragraph{Memory.} The memory has $M{=}2$ vectors. The initial memory $\mathbf{M}_1$ is a learned parameter, and the write map $\psi$ has the same form as the latent input map, with its own linear map and two slot embeddings. Memory vectors are inserted as input embeddings after the prompt and before the latents, and the bottleneck hides them from the action as it hides the prompt.

\paragraph{Bottleneck.} For attention layers, the bottleneck is a four-dimensional additive mask on the action tokens that removes every position before the first latent, which covers the image, the text and the memory. Gemma~4 alternates global and sliding-window attention layers, whose caches hold different positions, so each layer type receives its own mask. Qwen3.5 also has linear-attention (Gated DeltaNet) layers, which keep a recurrent state instead of keys and cannot be masked by position. For these layers, every latent step updates two states: the full state, which the latents read and which has absorbed the prompt, and a second state started from zero and updated by the latents only. The action reads and extends only the second state, which is the exact analogue of the attention mask.

\paragraph{Hyperparameters.} \Cref{tab:app-hparams} lists the hyperparameters of the three phases and \cref{tab:app-models} the per-model settings. LoRA (rank $64$, $\alpha{=}128$, dropout $0.05$) is applied to the attention and MLP projections of the language model, and the vision encoder is frozen. The new parameters (latent input map, slot embeddings, heads, memory) have their own learning rate. The global batch is reached by gradient accumulation. In phases~2 and~3, each move of a window is recomputed in the backward pass to save memory, which is exact because each move builds its own cache. The training seed (17, 137 or 1009) sets the initialization of the new parameters and the data order; the data are the same for all seeds.

\begin{table*}[t]
  \centering
  \small
  \setlength{\tabcolsep}{6pt}
  \begin{tabular}{@{}lccc@{}}
    \toprule
    & Phase 1 & Phase 2 & Phase 3 \\
    \midrule
    Initialization & pretrained VLM & phase 1 & phase 2 \\
    Puzzle types & 5 fully visible & all 7 & all 7 \\
    Training data & 74k moves & 98k moves, 28k windows & 15.4k episodes \\
    Length & 2 epochs ($\approx$4.6k steps) & 1 epoch ($\approx$0.9k steps) & 60 iterations \\
    Batch & 32 moves & 32 windows ($W{=}4$) & 32 puzzles $\times$ 8 episodes \\
    Optimizer & \multicolumn{3}{c}{AdamW, $\beta{=}(0.9, 0.95)$, no weight decay} \\
    Learning rate, LoRA & $2{\cdot}10^{-4}$ & $10^{-4}$ & $5{\cdot}10^{-6}$ \\
    Learning rate, new parameters & $10^{-3}$ & $10^{-3}$ & $5{\cdot}10^{-6}$ \\
    Schedule & \multicolumn{2}{c}{3\% linear warmup, cosine decay} & constant \\
    Gradient clipping & \multicolumn{3}{c}{1.0} \\
    Loss & \multicolumn{2}{c}{$\mathcal{L}_{\text{act}} + \mathcal{L}_{\text{distill}}$, $(\lambda_b,\lambda_a,\lambda_d,\lambda_\delta){=}(1,0.5,0.2,0.2)$} & policy gradient \\
    Depth & \multicolumn{2}{c}{$k' \sim \mathcal{U}\{0,\dots,4\}$ per step} & $k{=}4$ \\
    Memory & none & $M{=}2$, anchors & $M{=}2$, windows of 4 \\
    Random moves in data & 20\% & 20\% & none \\
    Actions in training & \multicolumn{2}{c}{solver labels (teacher forcing)} & sampled, temperature 1 \\
    Precision & \multicolumn{3}{c}{bfloat16} \\
    \bottomrule
  \end{tabular}
  \caption{\textbf{Training hyperparameters.} In phase 3, at most 48 windows per GPU and iteration enter the update.}
  \label{tab:app-hparams}
\end{table*}

\begin{table*}[t]
  \centering
  \small
  \setlength{\tabcolsep}{5pt}
  \begin{tabular}{@{}lllc@{}}
    \toprule
    Model & Checkpoint & Latents placed between & Micro-batch \\
    \midrule
    Qwen3-VL-4B & \texttt{Qwen/Qwen3-VL-4B-Thinking} & \texttt{<think>} and \texttt{</think>} & 4 \\
    Qwen2.5-VL-3B & \texttt{Qwen/Qwen2.5-VL-3B-Instruct} & the prompt and the answer (no thinking mode) & 4 \\
    Qwen3.5-4B & \texttt{Qwen/Qwen3.5-4B} & \texttt{<think>} and \texttt{</think>} & 4 \\
    Gemma 4 E4B & \texttt{google/gemma-4-E4B-it} & \texttt{<|channel>thought} and \texttt{<channel|>} & 2 \\
    GLM-4.1V-9B & \texttt{zai-org/GLM-4.1V-9B-Thinking} & \texttt{<think>} and \texttt{</think><answer>} & 1 \\
    \bottomrule
  \end{tabular}
  \caption{\textbf{Models.} The latents are followed by \texttt{Action:} and the move. For Qwen3.5, LoRA also covers the projections of the linear-attention layers; for GLM-4.1V, the fused gate and up projection. Micro-batch per GPU in phase 1; phase 2 uses 2 windows per GPU for every model.}
  \label{tab:app-models}
\end{table*}

\paragraph{Inference.} At test time the agent runs the prompt, the memory if any, and $(k'{+}1)\,m$ latent steps, then generates the action greedily, at most 12 tokens. The latents are deterministic, so an agent's play on a puzzle is deterministic.

\paragraph{Compute.} All experiments run on six NVIDIA RTX 6000 Ada GPUs (48\,GB). The number of GPUs per run grows with the model: Qwen2.5-VL-3B, Qwen3-VL-4B and Qwen3.5-4B train on two GPUs in phases~1 and~2 and on four in phase~3, Gemma~4 E4B on four GPUs in every phase, and GLM-4.1V-9B on four GPUs in phases~1 and~2 and on all six in phase~3. Since the global batch size is fixed, the number of GPUs does not change the results. Per training seed, the three phases take about 62 GPU-hours for Qwen3-VL-4B (17, 25 and 20 for phases~1, 2 and~3), 50 for Qwen2.5-VL-3B (14, 20 and 16), 74 for Qwen3.5-4B (20, 30 and 24), 81 for Gemma~4 E4B (22, 33 and 26) and 135 for GLM-4.1V-9B (36, 55 and 44). Phase~2 is the most expensive per update, because every window recomputes up to five moves with gradients flowing through the memory, and phase~3 spends most of its time playing episodes.
\section{Baseline Details}
\label{app:baselines}

All trained baselines use the same backbone, LoRA configuration, prompts, training puzzles, optimizer and number of epochs as \name{} phase~1 (Coconut adds its own curriculum, below), and differ only in what the agent produces or computes before the action. We describe them in the order of \cref{tab:comparison}.

\paragraph{Base model, thinking.} The \emph{No training} row evaluates the base checkpoints of Qwen3-VL-4B-Thinking, Gemma~4 E4B with thinking enabled, and GLM-4.1V-9B-Thinking with the same prompts and a budget of 4,096 thinking tokens per move. The budget is enforced as in the reasoning-budget study (Appendix~\ref{app:budget}): thinking stops at the budget, the thinking block is closed, and the model writes its action. The models use 4,026, 3,578 and 3,891 thinking tokens per move on average.

\paragraph{Action-only fine-tuning.} The agent has no latents ($m{=}0$): after the prompt, the thinking block (if any) is closed immediately and the agent writes \texttt{Action:} and the solver's move. It is trained with $\mathcal{L}_{\text{act}}$ only.

\paragraph{Text world model.} After the prefix \texttt{Board:}, the agent writes the current board as text, then \texttt{Plan:} and the next $k{=}4$ planned moves, each followed by the board after it, closes its thoughts and writes the action (\cref{fig:app-text-wm}). This follows the world-modeling reasoning of VAGEN and SPA~\cite{wang2025vagen,chen-etal-2026-llm-agents-fail}, with exact boards and plans from the same privileged reasoner that supervises our latents. At a dead end, the text is the current board followed by \texttt{This board can no longer be solved.} The whole text and the action are trained with next-token cross-entropy. At test time the agent generates up to 512 reasoning tokens greedily, on average 486, 512 and 454 tokens per move for Qwen3-VL-4B, Gemma~4 and GLM-4.1V.

\begin{figure}[t]
  \centering
  \footnotesize
  \setlength{\tabcolsep}{4pt}
  \begin{tabular}{@{}ccccc@{}}
    Board & 1.\ UP & 2.\ UP & 3.\ RIGHT & 4.\ DOWN \\[2pt]
    \ttfamily\begin{tabular}[t]{@{}l@{}}\#\#\#\#\#\#\\ \#....\#\\ \#.\$..\#\\ \#@.\#\#\#\\ \#.o..\#\\ \#\#\#\#\#\#\end{tabular} &
    \ttfamily\begin{tabular}[t]{@{}l@{}}\#\#\#\#\#\#\\ \#....\#\\ \#@\$..\#\\ \#..\#\#\#\\ \#.o..\#\\ \#\#\#\#\#\#\end{tabular} &
    \ttfamily\begin{tabular}[t]{@{}l@{}}\#\#\#\#\#\#\\ \#@...\#\\ \#.\$..\#\\ \#..\#\#\#\\ \#.o..\#\\ \#\#\#\#\#\#\end{tabular} &
    \ttfamily\begin{tabular}[t]{@{}l@{}}\#\#\#\#\#\#\\ \#.@..\#\\ \#.\$..\#\\ \#..\#\#\#\\ \#.o..\#\\ \#\#\#\#\#\#\end{tabular} &
    \ttfamily\begin{tabular}[t]{@{}l@{}}\#\#\#\#\#\#\\ \#....\#\\ \#.@..\#\\ \#.\$\#\#\#\\ \#.o..\#\\ \#\#\#\#\#\#\end{tabular} \\
  \end{tabular}
  \caption{\textbf{Text world model target} for a Sokoban level, written one board after another before \texttt{Action: UP} (\texttt{\#} wall, \texttt{.} floor, \texttt{o} target, \texttt{\$} box, \texttt{@} player). The same five boards supervise the five latent groups of \name{}, which never write them out.}
  \label{fig:app-text-wm}
\end{figure}

\paragraph{Separate world model and policy.} The text world model above serves as a separate world model. A second agent, the policy, is fine-tuned without latents on a prompt that appends the line \texttt{A separate world model looked at the screen and predicts the board and the next moves:} and the world model's text to the usual prompt. During training, this text is the exact board and plan from the reasoner; at test time, it is what the world-model checkpoint writes for the current screen. Every move therefore runs two models, in the spirit of imagine-then-plan agents~\cite{liu-etal-2026-imagine}; the world model writes 489, 512 and 472 tokens per move on average for the three families.

\paragraph{Coconut.} We follow the curriculum of Coconut~\cite{hao2025training}. The text world model's reasoning consists of $k{+}1{=}5$ steps: the current board and the four planned moves with their boards. Stage $s=1,\dots,5$ replaces the first $s$ steps with $s$ groups of $m{=}2$ latents, fed back through the same latent input map as \name{}, and still writes the remaining steps in text; the last stage writes no reasoning and acts after ten latents. Stage~1 starts from the text world model and stage $s$ from stage $s{-}1$, each with a fresh optimizer and half an epoch of training. As in the original method, the latents have no targets of their own, there is no bottleneck and the depth is fixed; we evaluate the last stage.

\paragraph{Visual-feature latents.} Following latent visual reasoning for mobile and vision-language agents~\cite{yang2026miragemobileagentsimplicit,li2026visionlanguageagentslearnlatent}, each latent group predicts the visual features of a screen instead of a symbolic board. The target for group $j$ is the screenshot after the first $j$ planned moves (the current screen for $j{=}0$, repeated once the plan ends), encoded by the frozen vision encoder and projector of the same model and averaged over its visual tokens. A linear head maps the mean of the group's latents to this space, and the loss is one minus the cosine similarity, with weight $1$, replacing $\mathcal{L}_{\text{distill}}$. The bottleneck and the random training depth are the same as for \name{}, so this baseline differs from \name{} only in its targets.

\paragraph{Ablations of \name{}.} \emph{W/o privileged targets} keeps the ten latents, the input map and the bottleneck but sets the distillation weights to zero, so the latents are shaped only through the action loss, as with pause tokens~\cite{goyal2024think}. \emph{W/o bottleneck} removes the attention mask, so the action can also attend to the image and text. \emph{W/o lookahead} keeps ten latents in a single group ($k{=}0$, $m{=}10$), trained to decode the current board only. All other settings are those of \name{} phase~1.
\section{Full Results}
\label{app:results}
\providecommand{\sd}[1]{\,{\tiny$\pm$#1}}

\Cref{tab:app-results-comparison,tab:app-results-phases} give the per-set results behind \cref{tab:comparison,tab:phases}. Every trained result is the mean over the three training seeds (17, 137 and 1009), with the standard deviation over the seeds after $\pm$; the averages over sets are exactly those reported in the main paper. The untrained base models have no training seed and are evaluated once.

\paragraph{Variation across seeds.} On a single set, the standard deviation over seeds is mostly below 5 points, as expected for 100 puzzles per set, and it is smallest near the ceiling. Averages over sets vary much less: the harder-set average varies by less than one point across seeds even for the ablations, for example $47.0 \pm 1.0$ without the bottleneck, $39.6 \pm 0.4$ without privileged targets and $32.1 \pm 0.7$ for the text world model (Qwen3-VL-4B).

\paragraph{Per-set results.} \name{} has the best result on every harder set in every family (\cref{tab:app-results-comparison}), except on \texttt{sokoban7} for Gemma~4 and GLM-4.1V, where the best latent methods are within half a point of each other near the ceiling. In \cref{tab:app-results-phases}, phase~3 improves on phase~2 or matches it on every one of the eleven sets for all five models, and the memory controls \emph{No carry} and \emph{Reset} are within about one point of phase~2 on the fully visible harder sets while staying far below it on the memory sets.

\begin{table*}[p]
  \centering
  \scriptsize
  \setlength{\tabcolsep}{2.5pt}
  \renewcommand{\arraystretch}{1.05}
  \resizebox{\textwidth}{!}{%
  \begin{tabular}{@{}l ccccccc cccccccc@{}}
    \toprule
    & \multicolumn{7}{c}{\textit{Training distribution}} & \multicolumn{8}{c}{\textit{Harder}} \\
    \cmidrule(lr){2-8} \cmidrule(l){9-16}
    Method & \texttt{hanoi} & \texttt{lightsout} & \texttt{maze} & \texttt{sliding3} & \texttt{sliding4} & \texttt{sokoban} & Avg & \texttt{hanoi\_long} & \texttt{lightsout6} & \texttt{maze\_big} & \texttt{sliding3\_long} & \texttt{sliding4\_long} & \texttt{sokoban7} & \texttt{sokoban\_long} & Avg \\
    \midrule
    \rowcolor{groupbg}\multicolumn{16}{c}{\textit{Qwen3-VL-4B}} \\
    Base model, thinking (4k) & 6 & 17 & 17 & 13 & 30 & 28 & 18.5 & 0 & 3 & 13 & 0 & 0 & 15 & 0 & 4.4 \\
    Action-only & 89.7\sd{1.5} & 58.7\sd{1.5} & 94.7\sd{1.2} & 90.3\sd{0.6} & 94.3\sd{0.6} & 97.3\sd{0.6} & 87.5 & 9.3\sd{3.5} & 73.3\sd{1.5} & 64.0\sd{1.7} & 20.3\sd{3.5} & 53.7\sd{3.5} & 96.7\sd{1.5} & 26.7\sd{4.5} & 49.1 \\
    Text world model & 89.7\sd{1.2} & 57.3\sd{3.2} & 94.7\sd{1.2} & 87.7\sd{1.5} & 93.3\sd{0.6} & 96.3\sd{1.5} & 86.5 & 0.0\sd{0.0} & 53.3\sd{4.2} & 17.7\sd{2.5} & 15.7\sd{4.0} & 45.3\sd{4.0} & 77.7\sd{1.5} & 15.3\sd{4.0} & 32.1 \\
    Separate world model + policy & 89.7\sd{0.6} & 56.7\sd{2.3} & 94.7\sd{1.2} & 88.3\sd{1.5} & 93.3\sd{2.1} & 95.3\sd{0.6} & 86.3 & 2.7\sd{2.5} & 57.3\sd{4.9} & 25.7\sd{2.9} & 18.0\sd{3.0} & 50.3\sd{1.2} & 78.7\sd{2.9} & 16.3\sd{4.0} & 35.6 \\
    Coconut & 91.3\sd{1.5} & 58.3\sd{1.2} & 96.7\sd{0.6} & 89.3\sd{0.6} & 95.7\sd{0.6} & 97.7\sd{1.2} & 88.2 & 12.7\sd{2.5} & 71.7\sd{4.0} & 67.3\sd{4.2} & 24.7\sd{2.9} & 61.3\sd{2.9} & 94.0\sd{1.0} & 30.3\sd{3.1} & 51.7 \\
    Visual-feature latents & 92.3\sd{0.6} & 59.7\sd{1.2} & 96.7\sd{1.5} & 91.3\sd{0.6} & 95.7\sd{1.2} & 97.3\sd{1.2} & 88.8 & 17.3\sd{5.0} & 78.0\sd{1.7} & 63.7\sd{2.3} & 27.3\sd{2.1} & 62.7\sd{2.1} & 95.3\sd{1.2} & 33.7\sd{3.5} & 54.0 \\
    \name{} w/o privileged targets & 93.7\sd{2.3} & 58.3\sd{1.5} & 95.3\sd{0.6} & 89.7\sd{2.5} & 95.3\sd{2.1} & 96.7\sd{0.6} & 88.2 & 1.0\sd{1.0} & 46.3\sd{4.2} & 54.3\sd{1.5} & 20.3\sd{3.5} & 51.7\sd{2.3} & 90.7\sd{1.2} & 12.7\sd{6.1} & 39.6 \\
    \name{} w/o bottleneck & 91.7\sd{0.6} & 57.3\sd{1.2} & 95.7\sd{2.3} & 88.3\sd{1.2} & 95.7\sd{0.6} & 97.3\sd{1.2} & 87.7 & 0.0\sd{0.0} & 58.7\sd{2.9} & 67.7\sd{2.9} & 20.3\sd{2.1} & 63.3\sd{2.3} & 91.7\sd{0.6} & 27.3\sd{5.0} & 47.0 \\
    \name{} w/o lookahead & 92.7\sd{0.6} & 59.7\sd{0.6} & 95.3\sd{0.6} & 89.3\sd{1.5} & 95.7\sd{1.5} & 97.3\sd{1.2} & 88.3 & 12.3\sd{2.3} & 75.7\sd{1.5} & 64.7\sd{2.1} & 24.0\sd{3.6} & 56.3\sd{2.3} & 95.7\sd{0.6} & 30.3\sd{4.5} & 51.3 \\
    \rowcolor{oursbg}\name{} & 93.3\sd{2.1} & 59.7\sd{2.5} & 97.3\sd{0.6} & 91.7\sd{0.6} & 96.7\sd{0.6} & 97.3\sd{0.6} & 89.3 & \textbf{21.3}\sd{4.9} & \textbf{84.3}\sd{1.2} & \textbf{76.0}\sd{2.6} & \textbf{32.7}\sd{2.9} & \textbf{66.7}\sd{3.8} & \textbf{98.3}\sd{0.6} & \textbf{37.7}\sd{3.2} & 59.6 \\
    \rowcolor{groupbg}\multicolumn{16}{c}{\textit{Gemma~4 E4B}} \\
    Base model, thinking (4k) & 4 & 11 & 15 & 9 & 24 & 21 & 14.0 & 0 & 2 & 8 & 0 & 0 & 12 & 1 & 3.3 \\
    Action-only & 86.7\sd{2.3} & 53.7\sd{2.1} & 92.7\sd{1.2} & 87.3\sd{1.2} & 90.3\sd{1.2} & 92.3\sd{2.1} & 83.8 & 8.3\sd{3.8} & 65.0\sd{2.6} & 59.7\sd{1.5} & 17.7\sd{5.1} & 47.3\sd{1.5} & 89.3\sd{2.1} & 20.7\sd{4.0} & 44.0 \\
    Text world model & 84.7\sd{2.1} & 54.3\sd{1.5} & 91.3\sd{0.6} & 86.3\sd{1.2} & 89.7\sd{0.6} & 93.7\sd{2.3} & 83.3 & 0.0\sd{0.0} & 46.7\sd{1.5} & 13.3\sd{2.9} & 12.7\sd{2.9} & 39.3\sd{4.0} & 71.3\sd{2.3} & 10.7\sd{3.1} & 27.7 \\
    Separate world model + policy & 84.7\sd{2.1} & 53.7\sd{1.5} & 92.3\sd{0.6} & 87.3\sd{1.5} & 90.3\sd{1.2} & 93.7\sd{0.6} & 83.7 & 1.7\sd{2.9} & 49.3\sd{3.5} & 22.0\sd{2.6} & 13.7\sd{4.0} & 42.3\sd{2.5} & 72.7\sd{3.5} & 12.3\sd{3.5} & 30.6 \\
    Coconut & 87.7\sd{2.3} & 54.7\sd{2.9} & 92.7\sd{0.6} & 87.3\sd{1.5} & 93.3\sd{0.6} & 95.3\sd{0.6} & 85.2 & 9.7\sd{3.8} & 63.3\sd{2.1} & 63.7\sd{2.3} & 20.3\sd{5.7} & 53.0\sd{3.6} & 90.3\sd{1.2} & 24.7\sd{3.1} & 46.4 \\
    Visual-feature latents & 87.3\sd{1.2} & 55.3\sd{2.5} & 94.7\sd{0.6} & 88.7\sd{2.3} & 93.3\sd{0.6} & 96.7\sd{1.5} & 86.0 & 16.3\sd{3.8} & 73.7\sd{1.2} & 55.3\sd{2.1} & 29.0\sd{2.6} & 52.3\sd{4.2} & \textbf{92.7}\sd{0.6} & 28.7\sd{4.0} & 49.7 \\
    \name{} w/o privileged targets & 87.7\sd{1.5} & 55.7\sd{1.5} & 92.3\sd{0.6} & 88.7\sd{2.1} & 91.3\sd{0.6} & 94.3\sd{2.1} & 85.0 & 0.7\sd{0.6} & 40.3\sd{1.5} & 47.7\sd{3.8} & 17.7\sd{1.5} & 45.3\sd{2.3} & 85.0\sd{1.7} & 11.3\sd{6.0} & 35.4 \\
    \name{} w/o bottleneck & 87.7\sd{2.1} & 55.3\sd{1.5} & 94.3\sd{0.6} & 86.3\sd{2.9} & 91.7\sd{1.2} & 95.7\sd{0.6} & 85.2 & 5.7\sd{3.2} & 63.3\sd{3.8} & 60.0\sd{2.6} & 20.3\sd{2.9} & 47.3\sd{1.5} & 88.7\sd{2.1} & 23.7\sd{4.9} & 44.1 \\
    \name{} w/o lookahead & 87.3\sd{1.2} & 55.7\sd{2.9} & 92.7\sd{1.2} & 87.3\sd{2.3} & 92.3\sd{0.6} & 94.7\sd{0.6} & 85.0 & 9.0\sd{5.0} & 66.3\sd{2.1} & 60.7\sd{0.6} & 21.3\sd{4.6} & 49.7\sd{1.5} & 90.3\sd{1.5} & 25.7\sd{3.5} & 46.1 \\
    \rowcolor{oursbg}\name{} & 88.3\sd{1.2} & 56.7\sd{2.1} & 94.3\sd{0.6} & 88.7\sd{2.5} & 92.7\sd{1.5} & 96.3\sd{0.6} & 86.2 & \textbf{22.7}\sd{3.2} & \textbf{77.0}\sd{4.0} & \textbf{66.7}\sd{1.5} & \textbf{31.3}\sd{3.5} & \textbf{59.3}\sd{2.9} & 92.3\sd{1.2} & \textbf{34.7}\sd{5.9} & 54.9 \\
    \rowcolor{groupbg}\multicolumn{16}{c}{\textit{GLM-4.1V-9B}} \\
    Base model, thinking (4k) & 7 & 22 & 24 & 18 & 35 & 33 & 23.2 & 1 & 5 & 17 & 2 & 1 & 19 & 0 & 6.4 \\
    Action-only & 94.3\sd{1.5} & 62.3\sd{1.5} & 97.7\sd{0.6} & 95.3\sd{1.2} & 97.7\sd{0.6} & 98.7\sd{1.5} & 91.0 & 25.7\sd{3.2} & 82.3\sd{2.1} & 82.3\sd{3.5} & 36.3\sd{4.6} & 69.0\sd{3.6} & 97.7\sd{0.6} & 40.7\sd{2.5} & 62.0 \\
    Text world model & 93.7\sd{0.6} & 61.3\sd{1.2} & 97.3\sd{0.6} & 95.7\sd{2.3} & 95.3\sd{0.6} & 97.7\sd{1.5} & 90.2 & 11.0\sd{1.7} & 71.7\sd{1.2} & 54.3\sd{3.1} & 27.7\sd{4.7} & 61.3\sd{2.5} & 92.7\sd{0.6} & 30.3\sd{4.9} & 49.9 \\
    Separate world model + policy & 93.3\sd{0.6} & 61.3\sd{1.2} & 95.7\sd{0.6} & 94.3\sd{0.6} & 95.7\sd{0.6} & 97.7\sd{1.2} & 89.7 & 14.7\sd{4.0} & 74.3\sd{2.1} & 58.7\sd{2.3} & 29.7\sd{2.9} & 63.3\sd{4.0} & 93.0\sd{0.0} & 32.3\sd{4.2} & 52.3 \\
    Coconut & 95.7\sd{0.6} & 61.7\sd{1.2} & 98.3\sd{0.6} & 94.3\sd{0.6} & 96.3\sd{0.6} & 98.7\sd{1.2} & 90.8 & 27.7\sd{4.5} & 84.3\sd{1.5} & 81.7\sd{2.1} & 40.0\sd{2.6} & 71.7\sd{2.9} & 98.3\sd{1.2} & 44.3\sd{3.2} & 64.0 \\
    Visual-feature latents & 95.3\sd{1.2} & 63.7\sd{1.2} & 98.3\sd{1.5} & 96.3\sd{0.6} & 96.7\sd{0.6} & 97.7\sd{0.6} & 91.3 & 30.3\sd{2.9} & 87.7\sd{1.2} & 75.3\sd{1.2} & 43.7\sd{2.3} & 70.0\sd{1.0} & \textbf{98.7}\sd{1.2} & 43.3\sd{2.9} & 64.1 \\
    \name{} w/o privileged targets & 95.3\sd{2.1} & 62.7\sd{2.5} & 96.7\sd{0.6} & 96.7\sd{1.5} & 95.3\sd{1.2} & 97.3\sd{0.6} & 90.7 & 18.3\sd{3.5} & 74.3\sd{1.5} & 65.3\sd{3.2} & 32.7\sd{2.9} & 65.0\sd{2.6} & 95.7\sd{0.6} & 33.7\sd{3.5} & 55.0 \\
    \name{} w/o bottleneck & 95.3\sd{0.6} & 63.3\sd{1.2} & 98.7\sd{1.2} & 95.7\sd{2.5} & 97.7\sd{2.1} & 97.3\sd{0.6} & 91.3 & 23.0\sd{3.5} & 82.3\sd{2.9} & 80.7\sd{0.6} & 36.3\sd{4.2} & 67.7\sd{4.0} & 97.3\sd{1.2} & 38.7\sd{4.0} & 60.9 \\
    \name{} w/o lookahead & 94.7\sd{0.6} & 63.3\sd{2.9} & 98.3\sd{1.2} & 94.7\sd{2.3} & 97.3\sd{1.5} & 98.7\sd{1.2} & 91.2 & 26.3\sd{3.8} & 84.7\sd{2.9} & 80.3\sd{2.3} & 39.0\sd{5.0} & 69.3\sd{1.5} & \textbf{98.7}\sd{1.2} & 43.7\sd{2.9} & 63.1 \\
    \rowcolor{oursbg}\name{} & 95.7\sd{1.2} & 65.3\sd{1.5} & 97.7\sd{1.2} & 95.7\sd{2.3} & 98.3\sd{1.2} & 98.3\sd{1.5} & 91.8 & \textbf{33.3}\sd{3.8} & \textbf{88.3}\sd{2.5} & \textbf{85.7}\sd{1.2} & \textbf{45.3}\sd{2.5} & \textbf{75.0}\sd{2.6} & \textbf{98.7}\sd{1.2} & \textbf{49.7}\sd{4.6} & 68.0 \\
    \bottomrule
  \end{tabular}}
  \caption{\textbf{Per-set results for \cref{tab:comparison}.} Success rate (\%) on each set (100 puzzles), mean $\pm$ standard deviation over three training seeds; the training-distribution sets are the \texttt{\_train} sets of \cref{tab:app-sets}. The best result on each harder set is in bold. Avg: mean over the sets of the group, as in \cref{tab:comparison}. The base models are evaluated once, with 4k thinking tokens per move.}
  \label{tab:app-results-comparison}
\end{table*}

\begin{table*}[p]
  \centering
  \scriptsize
  \setlength{\tabcolsep}{2.5pt}
  \renewcommand{\arraystretch}{1.05}
  \resizebox{\textwidth}{!}{%
  \begin{tabular}{@{}l cccccccc ccccc@{}}
    \toprule
    & \multicolumn{8}{c}{\textit{Harder}} & \multicolumn{5}{c}{\textit{Memory}} \\
    \cmidrule(lr){2-9} \cmidrule(l){10-14}
    Method & \texttt{hanoi\_long} & \texttt{lightsout6} & \texttt{maze\_big} & \texttt{sliding3\_long} & \texttt{sliding4\_long} & \texttt{sokoban7} & \texttt{sokoban\_long} & Avg & \texttt{mazemem\_train} & \texttt{mazemem\_big} & \texttt{cards\_train} & \texttt{cards\_big} & Avg \\
    \midrule
    \rowcolor{groupbg}\multicolumn{14}{c}{\textit{Qwen3-VL-4B}} \\
    Action-only & 9.3\sd{3.5} & 73.3\sd{1.5} & 64.0\sd{1.7} & 20.3\sd{3.5} & 53.7\sd{3.5} & 96.7\sd{1.5} & 26.7\sd{4.5} & 49.1 & 27.7\sd{4.7} & 16.3\sd{3.5} & 12.3\sd{4.7} & 5.7\sd{4.0} & 15.5 \\
    Action-only + RL & 13.3\sd{3.8} & 77.7\sd{2.3} & 66.3\sd{1.2} & 24.3\sd{2.3} & 57.0\sd{3.6} & 97.7\sd{0.6} & 33.7\sd{3.8} & 52.9 & 35.7\sd{2.5} & 22.3\sd{4.0} & 16.7\sd{2.1} & 9.3\sd{4.5} & 21.0 \\
    \name{} phase 1 & 21.3\sd{4.9} & 84.3\sd{1.2} & 76.0\sd{2.6} & 32.7\sd{2.9} & 66.7\sd{3.8} & 98.3\sd{0.6} & 37.7\sd{3.2} & 59.6 & 28.3\sd{4.9} & 17.7\sd{3.2} & 12.7\sd{2.3} & 5.3\sd{3.8} & 16.0 \\
    \emph{No carry} & 23.7\sd{3.2} & 82.7\sd{2.1} & 74.7\sd{2.5} & 32.0\sd{4.4} & 65.3\sd{3.2} & 97.3\sd{1.5} & 37.3\sd{4.6} & 59.0 & 47.7\sd{3.2} & 31.7\sd{1.2} & 43.3\sd{2.1} & 14.3\sd{3.8} & 34.2 \\
    \emph{Reset} & 23.7\sd{5.5} & 84.7\sd{1.5} & 76.0\sd{2.0} & 31.3\sd{4.0} & 65.3\sd{4.0} & 97.3\sd{2.3} & 37.7\sd{4.6} & 59.4 & 45.7\sd{2.3} & 30.7\sd{4.0} & 39.3\sd{1.2} & 12.3\sd{2.5} & 32.0 \\
    \name{} phase 2 & 25.7\sd{4.2} & 84.0\sd{2.6} & 77.3\sd{1.2} & 33.3\sd{3.8} & 65.3\sd{4.5} & 97.7\sd{1.2} & 37.7\sd{4.0} & 60.1 & 87.7\sd{1.2} & 61.3\sd{3.2} & 87.3\sd{1.5} & 49.7\sd{5.5} & 71.5 \\
    \rowcolor{oursbg}\name{} phase 3 & 31.3\sd{2.1} & 89.3\sd{2.9} & 84.0\sd{3.6} & 42.7\sd{4.7} & 71.7\sd{2.1} & 99.3\sd{0.6} & 48.7\sd{1.2} & 66.7 & 89.7\sd{0.6} & 68.7\sd{5.9} & 91.3\sd{0.6} & 53.3\sd{2.5} & 75.8 \\
    \rowcolor{groupbg}\multicolumn{14}{c}{\textit{Gemma~4 E4B}} \\
    Action-only & 8.3\sd{3.8} & 65.0\sd{2.6} & 59.7\sd{1.5} & 17.7\sd{5.1} & 47.3\sd{1.5} & 89.3\sd{2.1} & 20.7\sd{4.0} & 44.0 & 23.7\sd{2.3} & 12.7\sd{4.0} & 9.3\sd{4.0} & 3.3\sd{1.5} & 12.2 \\
    Action-only + RL & 11.3\sd{4.0} & 68.3\sd{1.2} & 63.3\sd{2.3} & 22.7\sd{2.1} & 51.7\sd{3.5} & 91.0\sd{0.0} & 26.7\sd{2.5} & 47.9 & 32.3\sd{2.9} & 18.7\sd{2.9} & 15.7\sd{3.1} & 7.3\sd{3.1} & 18.5 \\
    \name{} phase 1 & 22.7\sd{3.2} & 77.0\sd{4.0} & 66.7\sd{1.5} & 31.3\sd{3.5} & 59.3\sd{2.9} & 92.3\sd{1.2} & 34.7\sd{5.9} & 54.9 & 25.3\sd{4.5} & 12.7\sd{3.2} & 9.3\sd{4.6} & 4.7\sd{4.0} & 13.0 \\
    \emph{No carry} & 24.3\sd{3.1} & 75.3\sd{2.3} & 68.7\sd{4.6} & 29.7\sd{4.0} & 58.7\sd{3.1} & 93.0\sd{2.0} & 33.3\sd{4.0} & 54.7 & 43.7\sd{4.5} & 27.3\sd{4.2} & 38.3\sd{4.7} & 11.7\sd{4.6} & 30.2 \\
    \emph{Reset} & 23.3\sd{2.5} & 77.0\sd{2.0} & 67.3\sd{3.5} & 30.3\sd{3.1} & 59.7\sd{2.1} & 92.7\sd{1.2} & 35.7\sd{3.8} & 55.1 & 43.3\sd{4.0} & 30.3\sd{1.2} & 34.7\sd{2.3} & 15.7\sd{4.0} & 31.0 \\
    \name{} phase 2 & 23.7\sd{3.1} & 77.0\sd{2.0} & 68.7\sd{4.2} & 31.7\sd{4.2} & 59.3\sd{4.2} & 92.3\sd{2.1} & 35.3\sd{2.1} & 55.4 & 83.3\sd{2.1} & 56.7\sd{3.8} & 83.7\sd{2.9} & 45.3\sd{3.2} & 67.2 \\
    \rowcolor{oursbg}\name{} phase 3 & 32.7\sd{4.9} & 83.7\sd{2.3} & 76.7\sd{1.5} & 42.3\sd{4.0} & 67.3\sd{3.2} & 96.0\sd{1.0} & 45.3\sd{2.5} & 63.4 & 86.3\sd{2.1} & 61.7\sd{2.9} & 87.3\sd{1.2} & 49.7\sd{2.3} & 71.2 \\
    \rowcolor{groupbg}\multicolumn{14}{c}{\textit{GLM-4.1V-9B}} \\
    Action-only & 25.7\sd{3.2} & 82.3\sd{2.1} & 82.3\sd{3.5} & 36.3\sd{4.6} & 69.0\sd{3.6} & 97.7\sd{0.6} & 40.7\sd{2.5} & 62.0 & 34.3\sd{3.1} & 22.7\sd{2.5} & 16.7\sd{4.6} & 9.3\sd{2.3} & 20.8 \\
    Action-only + RL & 27.7\sd{2.5} & 85.0\sd{3.5} & 84.7\sd{2.5} & 39.3\sd{2.3} & 71.3\sd{2.9} & 98.3\sd{0.6} & 42.7\sd{3.2} & 64.1 & 43.0\sd{5.0} & 28.3\sd{2.3} & 20.7\sd{4.9} & 10.7\sd{2.1} & 25.7 \\
    \name{} phase 1 & 33.3\sd{3.8} & 88.3\sd{2.5} & 85.7\sd{1.2} & 45.3\sd{2.5} & 75.0\sd{2.6} & 98.7\sd{1.2} & 49.7\sd{4.6} & 68.0 & 36.7\sd{1.2} & 22.7\sd{5.0} & 17.3\sd{1.5} & 8.3\sd{4.5} & 21.2 \\
    \emph{No carry} & 35.7\sd{3.5} & 88.7\sd{2.3} & 85.3\sd{2.3} & 44.7\sd{2.5} & 74.3\sd{3.5} & 98.0\sd{1.7} & 48.3\sd{4.2} & 67.9 & 56.7\sd{3.8} & 40.3\sd{4.0} & 50.3\sd{1.5} & 18.7\sd{3.8} & 41.5 \\
    \emph{Reset} & 33.3\sd{3.5} & 89.3\sd{3.2} & 85.7\sd{0.6} & 46.7\sd{3.8} & 74.7\sd{2.5} & 98.0\sd{1.0} & 48.3\sd{5.0} & 68.0 & 51.7\sd{4.0} & 38.3\sd{2.5} & 46.7\sd{3.2} & 13.3\sd{4.7} & 37.5 \\
    \name{} phase 2 & 35.0\sd{1.7} & 89.3\sd{0.6} & 86.7\sd{2.5} & 46.3\sd{3.8} & 75.7\sd{2.5} & 98.7\sd{1.5} & 48.3\sd{2.5} & 68.6 & 92.3\sd{0.6} & 72.7\sd{4.5} & 94.7\sd{1.5} & 56.3\sd{3.2} & 79.0 \\
    \rowcolor{oursbg}\name{} phase 3 & 39.7\sd{4.7} & 91.7\sd{1.5} & 89.7\sd{2.3} & 52.3\sd{4.7} & 80.0\sd{1.0} & 99.3\sd{0.6} & 54.3\sd{3.8} & 72.4 & 93.3\sd{0.6} & 74.7\sd{0.6} & 96.7\sd{2.3} & 61.3\sd{4.5} & 81.5 \\
    \rowcolor{groupbg}\multicolumn{14}{c}{\textit{Qwen2.5-VL-3B}} \\
    Action-only & 5.3\sd{1.5} & 54.7\sd{2.1} & 45.7\sd{3.5} & 12.3\sd{4.6} & 39.7\sd{3.2} & 79.0\sd{2.6} & 15.3\sd{3.8} & 36.0 & 18.7\sd{3.8} & 7.3\sd{3.5} & 5.3\sd{4.9} & 1.7\sd{1.5} & 8.2 \\
    Action-only + RL & 7.7\sd{4.9} & 59.7\sd{3.1} & 51.0\sd{2.6} & 15.7\sd{3.8} & 42.3\sd{1.2} & 83.3\sd{2.3} & 19.3\sd{2.5} & 39.9 & 28.3\sd{1.5} & 15.3\sd{3.8} & 12.7\sd{5.9} & 5.7\sd{2.1} & 15.5 \\
    \name{} phase 1 & 16.3\sd{1.5} & 66.3\sd{4.2} & 57.0\sd{2.6} & 25.7\sd{2.5} & 49.7\sd{4.5} & 87.3\sd{2.5} & 28.7\sd{5.1} & 47.3 & 19.3\sd{3.1} & 9.7\sd{3.1} & 7.7\sd{2.3} & 1.3\sd{1.2} & 9.5 \\
    \emph{No carry} & 17.3\sd{3.2} & 64.3\sd{2.9} & 58.7\sd{2.9} & 24.7\sd{4.2} & 50.0\sd{3.6} & 87.7\sd{2.1} & 27.3\sd{4.2} & 47.1 & 36.3\sd{3.5} & 22.7\sd{2.3} & 31.7\sd{4.0} & 6.3\sd{3.8} & 24.2 \\
    \emph{Reset} & 18.0\sd{4.4} & 65.7\sd{3.1} & 58.3\sd{2.9} & 24.7\sd{4.0} & 50.3\sd{4.0} & 87.7\sd{2.5} & 27.3\sd{2.9} & 47.4 & 34.7\sd{3.5} & 24.3\sd{3.8} & 27.3\sd{4.0} & 9.7\sd{1.2} & 24.0 \\
    \name{} phase 2 & 19.3\sd{1.2} & 66.3\sd{2.1} & 59.0\sd{2.6} & 24.7\sd{3.2} & 50.7\sd{1.2} & 88.3\sd{1.2} & 27.7\sd{2.1} & 48.0 & 75.7\sd{2.3} & 48.3\sd{2.9} & 77.7\sd{1.2} & 38.3\sd{3.2} & 60.0 \\
    \rowcolor{oursbg}\name{} phase 3 & 29.3\sd{1.5} & 74.3\sd{1.2} & 67.3\sd{1.5} & 37.0\sd{1.7} & 61.7\sd{1.5} & 92.7\sd{1.2} & 38.7\sd{3.1} & 57.3 & 82.7\sd{1.2} & 56.7\sd{3.2} & 81.3\sd{1.5} & 44.3\sd{3.5} & 66.2 \\
    \rowcolor{groupbg}\multicolumn{14}{c}{\textit{Qwen3.5-4B}} \\
    Action-only & 13.3\sd{3.1} & 75.3\sd{1.5} & 65.7\sd{2.9} & 24.0\sd{3.5} & 54.7\sd{4.5} & 96.7\sd{0.6} & 31.3\sd{5.5} & 51.6 & 29.3\sd{4.9} & 17.3\sd{4.0} & 14.7\sd{6.0} & 6.7\sd{3.2} & 17.0 \\
    Action-only + RL & 16.3\sd{4.0} & 77.3\sd{1.5} & 70.7\sd{0.6} & 27.3\sd{2.3} & 58.7\sd{4.0} & 96.7\sd{1.5} & 37.0\sd{2.0} & 54.9 & 38.3\sd{3.2} & 24.3\sd{4.0} & 18.7\sd{5.1} & 8.7\sd{4.2} & 22.5 \\
    \name{} phase 1 & 25.7\sd{3.2} & 84.7\sd{3.1} & 76.3\sd{2.3} & 35.3\sd{2.9} & 67.3\sd{4.5} & 97.0\sd{1.0} & 41.7\sd{2.3} & 61.1 & 31.7\sd{4.2} & 17.7\sd{3.2} & 14.3\sd{5.7} & 6.3\sd{3.8} & 17.5 \\
    \emph{No carry} & 25.3\sd{4.5} & 83.7\sd{3.1} & 78.0\sd{1.7} & 35.3\sd{4.0} & 66.7\sd{4.0} & 97.7\sd{0.6} & 40.3\sd{4.0} & 61.0 & 49.7\sd{4.6} & 34.3\sd{3.2} & 46.3\sd{3.2} & 15.7\sd{4.0} & 36.5 \\
    \emph{Reset} & 25.7\sd{3.8} & 85.7\sd{2.1} & 78.0\sd{2.0} & 35.3\sd{3.1} & 66.3\sd{3.2} & 96.3\sd{1.2} & 40.7\sd{4.5} & 61.1 & 45.3\sd{3.8} & 32.7\sd{3.5} & 43.3\sd{5.9} & 11.7\sd{2.9} & 33.2 \\
    \name{} phase 2 & 27.3\sd{3.2} & 85.7\sd{4.5} & 78.3\sd{2.3} & 36.3\sd{2.1} & 66.7\sd{4.7} & 97.0\sd{1.0} & 40.7\sd{4.9} & 61.7 & 89.3\sd{0.6} & 64.3\sd{5.1} & 90.7\sd{0.6} & 51.7\sd{4.5} & 74.0 \\
    \rowcolor{oursbg}\name{} phase 3 & 34.7\sd{2.3} & 89.7\sd{1.2} & 84.7\sd{3.1} & 44.0\sd{5.0} & 73.3\sd{1.5} & 99.3\sd{0.6} & 46.3\sd{1.5} & 67.4 & 91.3\sd{2.1} & 69.3\sd{3.2} & 92.7\sd{0.6} & 56.7\sd{3.8} & 77.5 \\
    \bottomrule
  \end{tabular}}
  \caption{\textbf{Per-set results for \cref{tab:phases}.} Success rate (\%) on each set (100 puzzles), mean $\pm$ standard deviation over three training seeds. Action-only: fine-tuning on the solver's actions; + RL: followed by the GRPO of phase~3. \emph{No carry}: phase~2 training with the memory reset at every move; \emph{Reset}: the phase-2 model with its memory reset at test time. Avg: mean over the sets of the group, as in \cref{tab:phases}; for \emph{No carry} and \emph{Reset}, the harder-set averages are not in \cref{tab:phases}.}
  \label{tab:app-results-phases}
\end{table*}
\clearpage

\section{Latent Analysis}
\label{app:latents}

This appendix gives the full results behind \cref{sec:inside}: how the number and arrangement of the latents matter, how accuracy changes with the number of lookahead groups run at test time, and what the latents encode during play.

\paragraph{Number and arrangement of latents.} \Cref{tab:app-count} varies the lookahead depth $k$ and the number of latents per group $m$ in all three families. At a fixed budget of ten latents, moving them from the current board ($k{=}0$) to one future board ($k{=}1$) and to four ($k{=}4$) improves the harder puzzles step by step, whereas spending all ten on the current board is barely better than no latents. Adding latents per group helps only up to two: one latent per group loses 2 to 3 points, and four add less than a point. Five latents that look ahead beat ten that do not in every family. Very deep lookahead with one latent per group ($k{=}9$, $m{=}1$) matches the default on average but redistributes the gains: it adds 3 to 4 points on the longest-horizon sets (\texttt{hanoi\_long}, \texttt{sliding3\_long}, \texttt{sokoban\_long}) and loses 1 to 3 points on the largest boards (\texttt{lightsout6}, \texttt{maze\_big}), where a single vector must hold a whole board; this pattern is the same in all three families. On the training distribution, all configurations are within about three points of each other, so the differences come from generalization.

\begin{table}[t]
  \centering
  \small
  \setlength{\tabcolsep}{4pt}
  \resizebox{\columnwidth}{!}{%
  \begin{tabular}{@{}lcccccc@{}}
    \toprule
    Configuration & Latents & $k$ & $m$ & Qwen3-VL & Gemma~4 & GLM-4.1V \\
    \midrule
    No latents (action-only) & 0 & none & 0 & 49.1 & 44.0 & 62.0 \\
    Current board only & 10 & 0 & 10 & 51.3 & 46.1 & 63.1 \\
    One step ahead & 10 & 1 & 5 & 55.6 & 50.4 & 65.7 \\
    \rowcolor{oursbg}\name{} (default) & 10 & 4 & 2 & 59.6 & 54.9 & 68.0 \\
    Nine steps ahead & 10 & 9 & 1 & 60.3 & 55.1 & 69.0 \\
    \midrule
    One latent per group & 5 & 4 & 1 & 56.9 & 51.9 & 65.9 \\
    Four latents per group & 20 & 4 & 4 & 60.1 & 55.7 & 68.7 \\
    \bottomrule
  \end{tabular}}
  \caption{\textbf{Number and arrangement of latents.} Success rate (\%) on the harder puzzles (7 sets), averaged over three training seeds, after phase~1. Latents $=(k{+}1)\,m$. The upper block keeps ten latents and changes only how far they look ahead.}
  \label{tab:app-count}
\end{table}

\begin{figure*}[t]
  \centering
  \includegraphics[width=0.8\textwidth]{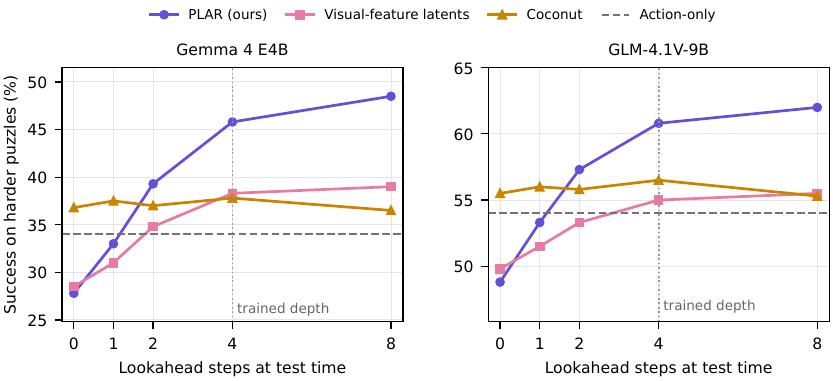}
  \caption{\textbf{Thinking longer at test time, Gemma~4 E4B and GLM-4.1V-9B.} Agents trained with four lookahead steps and run with fewer or more at test time; success on the four longest-horizon harder sets (\texttt{hanoi\_long}, \texttt{maze\_big}, \texttt{sliding4\_long}, \texttt{sokoban\_long}), averaged over three training seeds. As for Qwen3-VL-4B (\cref{fig:depth}), only latents that are supervised with the future and cannot be bypassed turn extra steps into accuracy.}
  \label{fig:app-depth}
\end{figure*}

\paragraph{Test-time depth in all three families.} \Cref{fig:app-depth} repeats \cref{fig:depth} for Gemma~4 and GLM-4.1V, and \cref{tab:app-depth,tab:app-depth9} give every run. The pattern is the same in all three families. Every run with the bottleneck and board targets improves as more groups are run, up to its own trained depth: from no lookahead to four steps, \name{} gains 18.5, 18.0 and 12.0 points, and the run trained with nine steps keeps improving up to nine. Beyond the trained depth, the runs trained with four steps still gain up to 3 points at eight steps, while the runs trained with one or nine steps stay flat. Coconut, which has no bottleneck, is flat at every depth (within 1.3 points), so its latents are bypassed. Visual-feature latents, which keep the bottleneck but predict screen features, also improve with depth, but by about half as much as \name{}, and stay 6 to 10 points lower at eight steps. Without lookahead, the bottleneck leaves the action only the two latents of the current board, and the agent is below action-only fine-tuning; the lookahead groups are what make the bottleneck pay off.

\begin{table*}[t]
  \centering
  \small
  \setlength{\tabcolsep}{4pt}
  \begin{tabular}{@{}lc ccccc ccccc ccccc@{}}
    \toprule
    & & \multicolumn{5}{c}{Qwen3-VL-4B} & \multicolumn{5}{c}{Gemma~4 E4B} & \multicolumn{5}{c}{GLM-4.1V-9B} \\
    \cmidrule(lr){3-7} \cmidrule(lr){8-12} \cmidrule(l){13-17}
    Run & Trained $k$ & 0 & 1 & 2 & 4 & 8 & 0 & 1 & 2 & 4 & 8 & 0 & 1 & 2 & 4 & 8 \\
    \midrule
    \rowcolor{oursbg}\name{} ($m{=}2$) & 4 & 32.0 & 37.8 & 43.8 & 50.5 & 53.3 & 27.8 & 33.0 & 39.3 & 45.8 & 48.5 & 48.8 & 53.3 & 57.3 & 60.8 & 62.0 \\
    $m{=}1$ & 4 & 30.3 & 36.3 & 41.5 & 47.3 & 48.5 & 25.8 & 31.3 & 37.3 & 42.5 & 43.5 & 47.5 & 51.8 & 55.5 & 58.3 & 59.3 \\
    $m{=}4$ & 4 & 34.3 & 40.5 & 46.0 & 51.0 & 52.3 & 29.5 & 36.0 & 42.3 & 47.0 & 47.8 & 50.3 & 54.8 & 58.8 & 61.8 & 62.8 \\
    $m{=}5$ & 1 & 37.5 & 45.8 & 46.3 & 46.0 & 45.3 & 32.3 & 40.8 & 41.5 & 41.0 & 39.8 & 52.0 & 58.0 & 58.3 & 57.8 & 58.0 \\
    \midrule
    Coconut & 4 & 42.0 & 42.8 & 42.5 & 43.0 & 42.3 & 36.8 & 37.5 & 37.0 & 37.8 & 36.5 & 55.5 & 56.0 & 55.8 & 56.5 & 55.3 \\
    Visual-feature latents & 4 & 33.5 & 36.8 & 40.5 & 44.0 & 45.0 & 28.5 & 31.0 & 34.8 & 38.3 & 39.0 & 49.8 & 51.5 & 53.3 & 55.0 & 55.5 \\
    \midrule
    Action-only & none & \multicolumn{5}{c}{38.3} & \multicolumn{5}{c}{34.0} & \multicolumn{5}{c}{54.0} \\
    \bottomrule
  \end{tabular}
  \caption{\textbf{Success (\%) by number of lookahead steps run at test time.} Mean over the four longest-horizon harder sets and three training seeds. Columns give the lookahead steps $k'$ at test time; each run is trained with the depth in the second column. At the trained depth, the values equal the mean of the per-set results of these four sets in Appendix~\ref{app:results}.}
  \label{tab:app-depth}
\end{table*}

\begin{table}[t]
  \centering
  \small
  \setlength{\tabcolsep}{4pt}
  \begin{tabular}{@{}lcccccc@{}}
    \toprule
    Lookahead steps $k'$ & 0 & 1 & 2 & 4 & 9 & 12 \\
    \midrule
    Qwen3-VL-4B & 29.8 & 34.5 & 39.3 & 46.0 & 52.0 & 51.3 \\
    Gemma~4 E4B & 24.3 & 29.0 & 34.8 & 41.0 & 46.5 & 46.0 \\
    GLM-4.1V-9B & 46.5 & 50.8 & 54.8 & 58.8 & 62.0 & 61.5 \\
    \bottomrule
  \end{tabular}
  \caption{\textbf{Agent trained with nine lookahead steps} ($m{=}1$), run with 0 to 12 steps at test time; same sets and averaging as \cref{tab:app-depth}. Accuracy rises up to the trained depth of nine and does not improve beyond it.}
  \label{tab:app-depth9}
\end{table}

\begin{figure*}[t]
  \centering
  \includegraphics[width=0.95\textwidth]{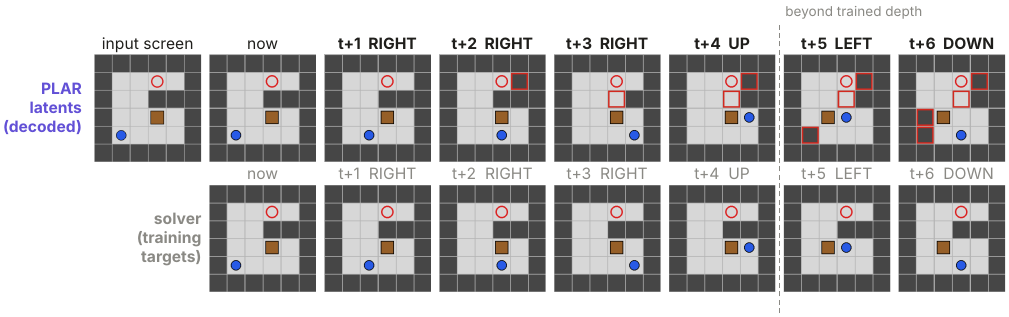}
  \caption{\textbf{Reading the latent plan beyond the trained depth.} The puzzle of \cref{fig:plan} (an unseen long Sokoban puzzle), with the Qwen3-VL-4B agent trained with four lookahead steps and run with six. Top: boards and moves decoded from each latent group by the training-time heads; red frames mark cells that differ from the solver's plan (bottom). The two groups beyond the trained depth still decode the solver's next moves.}
  \label{fig:app-plan-k6}
\end{figure*}

\paragraph{Decoding beyond the trained depth.} \Cref{fig:app-plan-k6} runs the agent of \cref{fig:plan} on the same puzzle with six lookahead groups instead of the four it was trained with. The decoded moves of the two extra groups, \texttt{LEFT} and \texttt{DOWN}, are again the solver's next moves, and the box and the player are in the right place in every decoded board; the errors, marked in red, are all walls, and they become more frequent with the depth.

\begin{figure*}[t]
  \centering
  \includegraphics[width=\textwidth]{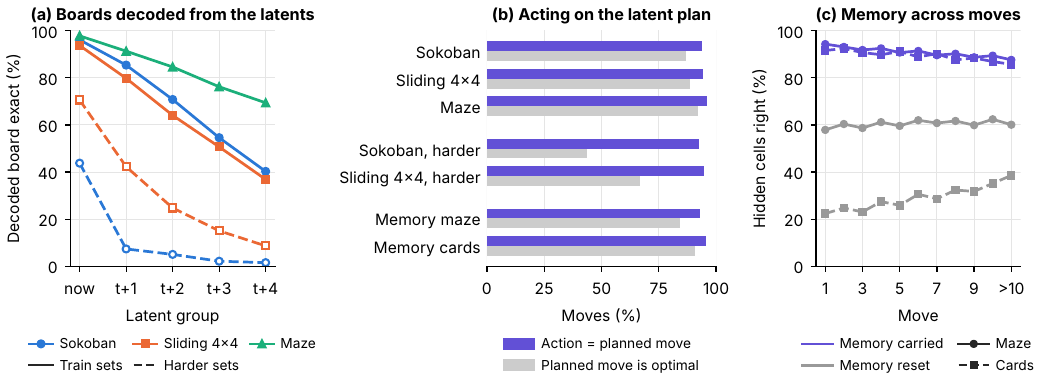}
  \caption{\textbf{What the latents encode during play} (Qwen3-VL-4B, 20 puzzles per set; a selection of the sets, all sets are in \cref{tab:app-probe}). (a) Share of moves in which the board decoded from each group equals the solver's board exactly, on training-distribution sets and on harder sets with longer solutions. (b) Share of moves in which the action equals the move decoded from the first lookahead group (the planned move), and in which that move is optimal. (c) Share of hidden cells decoded correctly in the memory puzzles, by move, with the memory carried across moves and reset at every move.}
  \label{fig:app-probe}
\end{figure*}

\paragraph{Probing the latents during play.} To measure what the latents hold over many moves, we let the Qwen3-VL-4B agent play 20 puzzles from the test seeds of every set and decode every latent group with the training-time heads at every move (\cref{fig:app-probe,tab:app-probe}); the phase-1 agent plays the fully visible sets and the phase-2 agent the memory sets. In every one of the 15 sets, covering all seven puzzle types, \textbf{the action equals the first move of the decoded plan} in 92 to 96\% of the moves. This holds whether or not the planned move is optimal: how often it is optimal varies widely across puzzles and sets, from 44\% to 92\%, but the action follows the plan in every case, so the latents are what the agent acts on. On the training distribution, the decoded current board is exact in 93 to 98\% of the moves; boards decoded further ahead are exact less often, since a single wrong cell makes a board inexact, but more than 90\% of the cells are right at every depth in every set we decode. On the harder sets with longer solutions, exact boards are rarer beyond the first step, while the share of correct cells stays above 90\%. In the memory puzzles, the board decoded from the latents keeps 86 to 94\% of the hidden cells right throughout the episode when the memory is carried, against about 60\% for the maze and 22 to 39\% for the cards when it is reset at every move.

\begin{table}[t]
  \centering
  \small
  \setlength{\tabcolsep}{4pt}
  \resizebox{\columnwidth}{!}{%
  \begin{tabular}{@{}lcccc@{}}
    \toprule
    & Action follows & Planned move & \multicolumn{2}{c}{Board cells right} \\
    Set & the plan & optimal & now & $t{+}4$ \\
    \midrule
    \rowcolor{groupbg}\multicolumn{5}{c}{\textit{Training distribution}} \\
    \texttt{sokoban\_train} & 93.7 & 86.9 & 99.8 & 95.9 \\
    \texttt{sliding3\_train} & 95.1 & 85.8 & 99.6 & 94.5 \\
    \texttt{sliding4\_train} & 94.2 & 88.5 & 99.5 & 94.3 \\
    \texttt{lightsout\_train} & 93.4 & 56.2 & 99.5 & 90.2 \\
    \texttt{hanoi\_train} & 95.6 & 85.1 & 99.7 & 96.3 \\
    \texttt{maze\_train} & 96.1 & 92.0 & 99.9 & 97.8 \\
    \rowcolor{groupbg}\multicolumn{5}{c}{\textit{Harder, longer solutions}} \\
    \texttt{sokoban\_long} & 92.4 & 43.7 & 97.2 & 91.4 \\
    \texttt{sliding3\_long} & 93.6 & 62.5 & 97.8 & 90.7 \\
    \texttt{sliding4\_long} & 94.8 & 66.8 & 97.6 & 91.3 \\
    \rowcolor{groupbg}\multicolumn{5}{c}{\textit{Harder, larger boards or more disks}} \\
    \texttt{sokoban7} & 94.2 & 86.7 & \multicolumn{2}{c}{\multirow{4}{*}{\shortstack{not decoded:\\ size unseen\\ in training}}} \\
    \texttt{lightsout6} & 92.7 & 63.1 & & \\
    \texttt{hanoi\_long} & 93.8 & 47.3 & & \\
    \texttt{maze\_big} & 94.5 & 54.1 & & \\
    \rowcolor{groupbg}\multicolumn{5}{c}{\textit{Memory}} \\
    \texttt{mazemem\_train} & 93.1 & 84.3 & \multicolumn{2}{c}{hidden: 87.6 to 94.3} \\
    \texttt{cards\_train} & 95.6 & 90.6 & \multicolumn{2}{c}{hidden: 85.7 to 92.4} \\
    \bottomrule
  \end{tabular}}
  \caption{\textbf{Probe results} (\%, share of moves or cells; Qwen3-VL-4B, 20 puzzles per set). The training-time heads were trained only on the board sizes and disk counts of the training puzzles, so we decode boards only on sets with those sizes; moves are decoded on every set. For the memory puzzles, the last columns give the range over moves of the share of hidden cells decoded correctly with the memory carried.}
  \label{tab:app-probe}
\end{table}

\paragraph{What reinforcement learning changes.} We repeat the probe on the harder sets before and after phase~3. The planned move is optimal as often as before ($61.4\%$ and $61.7\%$ of the moves), but the action equals the planned move in $96.6\%$ of the moves instead of $93.6\%$, so the agent departs from its plan in $3.4\%$ of the moves instead of $6.4\%$. Over a 20-move episode, if departures were independent, the chance of never departing from the plan would rise from about $27\%$ to $50\%$. Reinforcement learning therefore does not change what the agent plans but makes it act on the plan more consistently, which is what matters on long puzzles where a single move against the plan can lead to a dead end (Appendix~\ref{app:qual}).
\section{Additional Qualitative Examples}
\label{app:qual}

All examples use the Qwen3-VL-4B agent on puzzles it has never seen. Boards and moves are decoded from the latents with the training-time heads, which are not used to act, and screens are replayed from each puzzle's seed. We show the full episodes of the Sokoban puzzle of \cref{fig:plan}, the latent plan and the episodes on a maze and a sliding puzzle, the full episode of the memory maze of \cref{fig:memory}, a memory cards game, and the example before and after reinforcement learning discussed in \cref{sec:memory-rl}.

\begin{figure*}[t]
  \centering
  \includegraphics[width=0.9\textwidth]{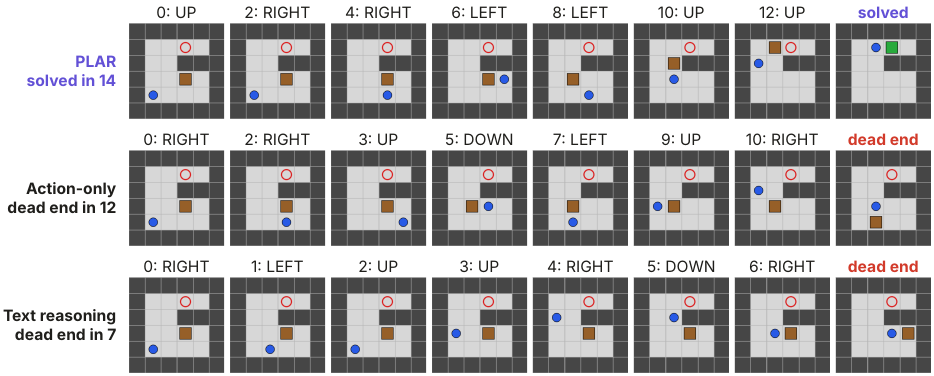}
  \caption{\textbf{Episodes on the Sokoban puzzle of \cref{fig:plan}} (\texttt{sokoban\_long}, optimal solution 12 moves). Each column is the screen before the move written above it. \name{} solves the puzzle in 14 moves; action-only fine-tuning and the text world model push the box into positions from which it can no longer reach the target.}
  \label{fig:app-sokoban}
\end{figure*}

\paragraph{Sokoban.} \Cref{fig:app-sokoban} shows the three agents on the puzzle of \cref{fig:plan}, which needs 12 moves. \name{} solves it in 14. Action-only fine-tuning walks around the box and pushes it against the bottom wall at its 12th move, and the text world model pushes it against the right wall at its 7th move; in both cases the box can no longer reach the target.

\begin{figure*}[t]
  \centering
  \includegraphics[width=0.9\textwidth]{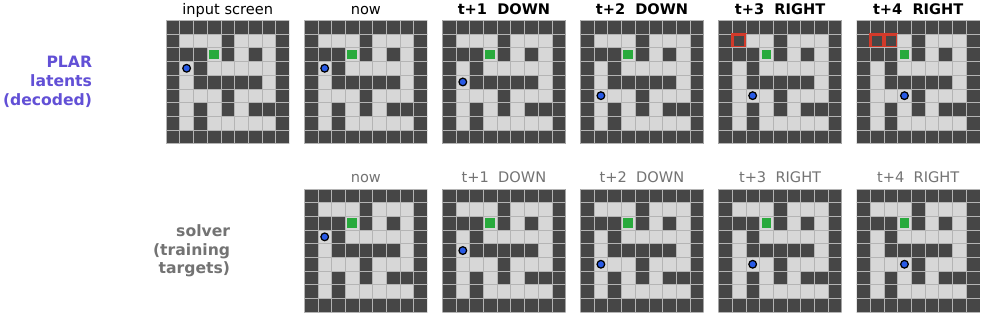}
  \caption{\textbf{The latent plan on a maze.} Top: boards and moves decoded from each latent group at the first move; red frames mark cells that differ from the solver's plan (bottom). The current board and the next two boards are exact, and the errors at $t{+}3$ and $t{+}4$ are two floor cells far from the route.}
  \label{fig:app-maze-plan}
\end{figure*}

\begin{figure*}[t]
  \centering
  \includegraphics[width=0.75\textwidth]{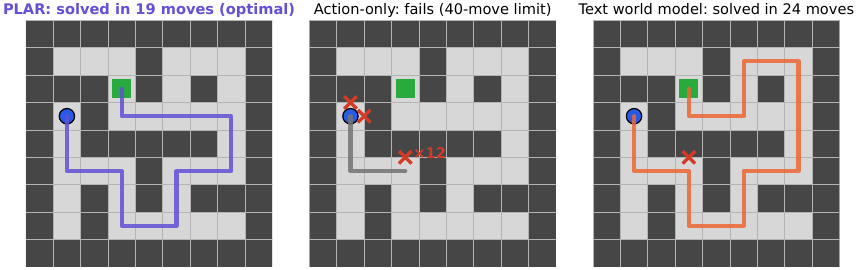}
  \caption{\textbf{Episodes on the maze of \cref{fig:app-maze-plan}.} Paths of the three agents; red crosses mark moves into a wall, with the number of repetitions. \name{} takes the optimal route. Action-only fine-tuning stays at the first junction until the 40-move limit. The text world model walks into a wall that its written board left out, then detours around a wall that it wrote by mistake.}
  \label{fig:app-maze-episodes}
\end{figure*}

\paragraph{Maze.} In the maze of \cref{fig:app-maze-plan} (\texttt{maze\_train}, $9{\times}9$, optimal solution 19 moves), the goal is two cells from the agent but walled off, so the optimal route first leads \emph{away} from it. The latents decode this route: the current board and the next two boards are exact, the four decoded moves are the solver's, and the only errors are two floor cells in a dead-end corner far from the route. \Cref{fig:app-maze-episodes} shows the episodes. \name{} follows the optimal route and solves the maze in 19 moves. Action-only fine-tuning reaches the first junction and then repeats \texttt{LEFT}, \texttt{RIGHT}, \texttt{UP} into the same wall until the move limit. The text world model writes a board with a wall missing, walks into that wall, and later writes a wall that does not exist and takes a four-move detour around it; it solves the maze in 24 moves.

\begin{figure*}[t]
  \centering
  \includegraphics[width=0.75\textwidth]{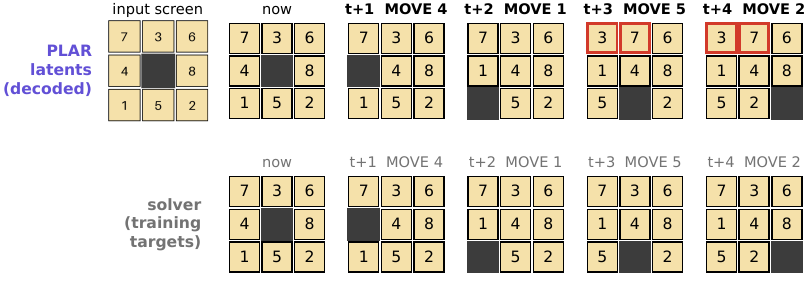}
  \caption{\textbf{The latent plan on a sliding puzzle} (\texttt{sliding3\_long}, optimal solution 20 moves). Top: boards and moves decoded from each latent group at the first move; red frames mark tiles that differ from the solver's plan (bottom). All four decoded moves are the solver's.}
  \label{fig:app-sliding-plan}
\end{figure*}

\begin{figure}[t]
  \centering
  \includegraphics[width=\columnwidth]{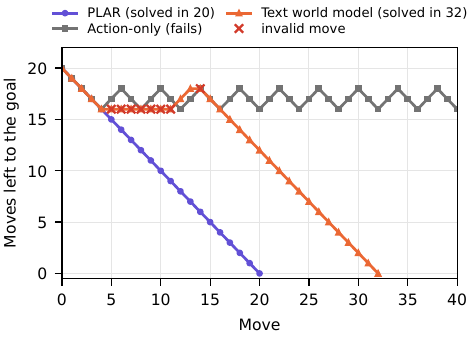}
  \caption{\textbf{Episodes on the sliding puzzle of \cref{fig:app-sliding-plan}}, as the number of moves left to the goal after every move. Red crosses mark invalid moves, which leave the board unchanged.}
  \label{fig:app-sliding-episodes}
\end{figure}

\paragraph{Sliding puzzle.} \Cref{fig:app-sliding-plan} shows a $3{\times}3$ sliding puzzle from the harder set, with an optimal solution of 20 moves. The decoded current board and the next two boards are exact, and the four decoded moves are the solver's; at $t{+}3$ and $t{+}4$, the decoded boards swap two tiles in the top row, which the plan does not move. \Cref{fig:app-sliding-episodes} follows the three episodes by the number of moves left to the goal, computed by the exact solver after every move. \name{} brings it down by one at every move and solves the puzzle in 20 moves, the optimum. After the same four opening moves, action-only fine-tuning slides the same two tiles back and forth until the move limit, and the text world model makes eight invalid moves, trying to move tiles that are not next to the empty cell, before it solves the puzzle in 32 moves.

\begin{figure*}[t]
  \centering
  \includegraphics[width=0.9\textwidth]{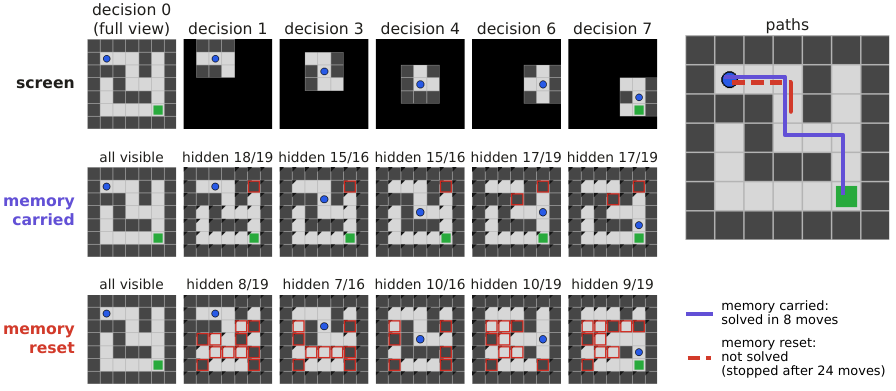}
  \caption{\textbf{Full episode of the memory maze of \cref{fig:memory}.} Top: the screens, which show the whole maze only at decision 0. Middle and bottom: the board decoded from the latents with the memory carried and with the memory reset at every decision; dark corners mark cells hidden on the screen, red frames mark wrong cells, and the labels count the hidden cells decoded correctly. Right: the paths of the two episodes.}
  \label{fig:app-memory-maze}
\end{figure*}

\paragraph{Memory maze.} \Cref{fig:app-memory-maze} gives the full episode of \cref{fig:memory}, an unseen memory maze from the qualitative evaluation set with an optimal solution of 8 moves. With the memory carried, the decoded board keeps 15 to 18 of the 16 to 19 hidden cells right at every move, and the agent reaches the goal in 8 moves. With the memory reset at every move, only 7 to 10 hidden cells are right, and the agent does not find the way to the goal; we stop this episode after 24 moves.

\begin{figure*}[t]
  \centering
  \includegraphics[width=0.95\textwidth]{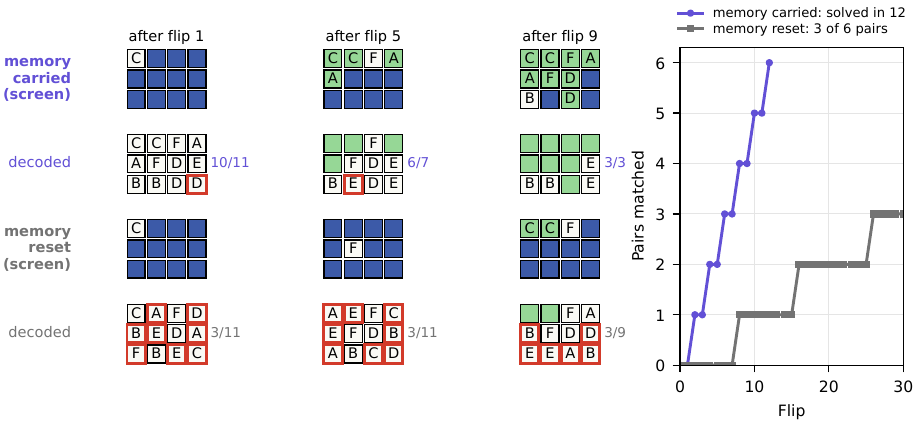}
  \caption{\textbf{Memory cards with the memory carried and reset.} Left: the screens after flips 1, 5 and 9 (face-down cards blue, matched cards green) and the boards decoded from the latents, with red frames on face-down cards whose letter is decoded wrongly and the number of face-down cards decoded correctly. Right: pairs matched after each flip.}
  \label{fig:app-cards}
\end{figure*}

\paragraph{Memory cards.} In the card game of \cref{fig:app-cards} (\texttt{cards\_train}, $3{\times}4$, 6 pairs), every card is face up only on the first screen. With the memory carried, the agent turns over each pair with exactly two flips and solves the game in 12 flips, the optimum, and the decoded board keeps the letters of almost all face-down cards. With the memory reset at every move, the decoded letters of face-down cards are mostly wrong, the agent flips cards it has already seen without matching them, and it finds only 3 of the 6 pairs within the 30-flip limit.

\begin{figure*}[t]
  \centering
  \includegraphics[width=0.8\textwidth]{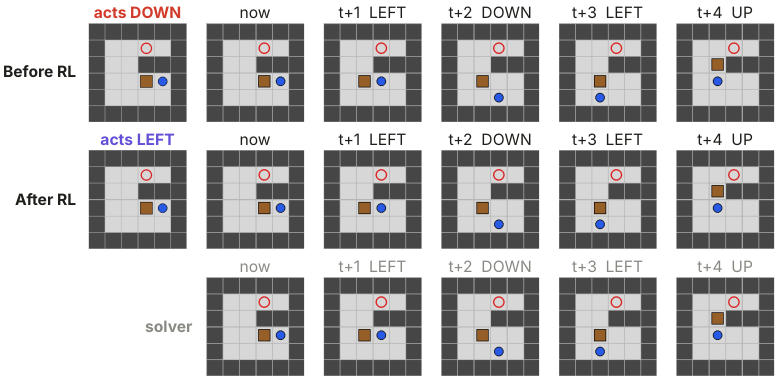}\\[6pt]
  \includegraphics[width=0.9\textwidth]{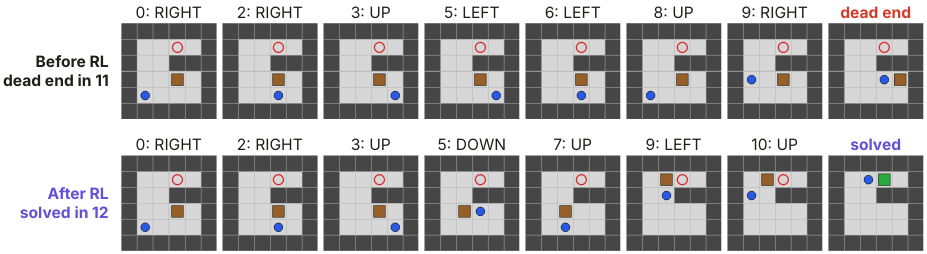}
  \caption{\textbf{Before and after reinforcement learning} on the Sokoban puzzle of \cref{fig:plan}. Top: at the fifth move, the agents before and after phase~3 decode the same plan as the solver (bottom row), but only the agent after reinforcement learning acts on it. Bottom: the two episodes; before reinforcement learning, the agent reaches a dead end after 11 moves, and after it, the agent solves the puzzle in 12 moves.}
  \label{fig:app-rl}
\end{figure*}

\paragraph{Before and after reinforcement learning.} \Cref{fig:app-rl} returns to the Sokoban puzzle of \cref{fig:plan} and compares the phase-2 agent with the same agent after phase~3. At the fifth move, both agents decode the same plan, which is the solver's. The agent before reinforcement learning nevertheless moves \texttt{DOWN}, against its own plan, and later pushes the box against the right wall, where it can no longer reach the target; after reinforcement learning, the agent moves \texttt{LEFT} as planned and solves the puzzle in 12 moves, the optimum. This is the change measured in Appendix~\ref{app:latents}: the plan stays the same, and the agent follows it more consistently.

\section{Reasoning-Budget Sweep}
\label{app:budget}

This appendix details the preliminary study of \subfigref{fig:teaser}{a}, in which untrained vision-language models play three puzzle types with a thinking budget per move that grows from 0 to 8k tokens, to measure how much thinking at test time helps and what it costs, and the untrained baselines of \cref{tab:comparison}.

\paragraph{Setup.} We evaluate five untrained models: Qwen3-VL-8B-Instruct, Qwen3-VL-8B-Thinking and Qwen3-VL-32B-Thinking~\cite{bai2025qwen3vltechnicalreport}, Kimi-VL-A3B-Thinking~\cite{kimiteam2025kimivltechnicalreport} and Kimi K3~\cite{kimiteam2026kimik3openfrontier}, with budgets of 0, 128, 256, 512, 1k, 2k, 4k and 8k thinking tokens per move. All models receive the prompts of \cref{fig:app-prompt}. The open models run locally with budget forcing in the style of s1~\cite{muennighoff-etal-2025-s1}: the model thinks for at most the budget, the thinking is then cut and its closing tag appended, and the model writes its action; with a budget of 0, the thinking block is closed immediately. Qwen3-VL-8B-Instruct has no thinking mode and is asked to think between \texttt{<think>} tags when the budget is positive. Kimi K3 is queried through its API with its reasoning tokens limited to the budget. We sample with temperature $0.6$ and top-$p$ $0.95$ for the Qwen thinking models, $0.7$ and $0.8$ for Qwen3-VL-8B-Instruct, $0.8$ and $1.0$ for Kimi-VL, and the API defaults for Kimi K3. Each model plays the same 30 puzzles of each of the three budget-study sets (Sokoban, sliding puzzle and Lights Out; \cref{tab:app-sets}), and \name{} plays the same puzzles with ten latents and no thinking tokens.

\begin{figure*}[t]
  \centering
  \includegraphics[width=0.9\textwidth]{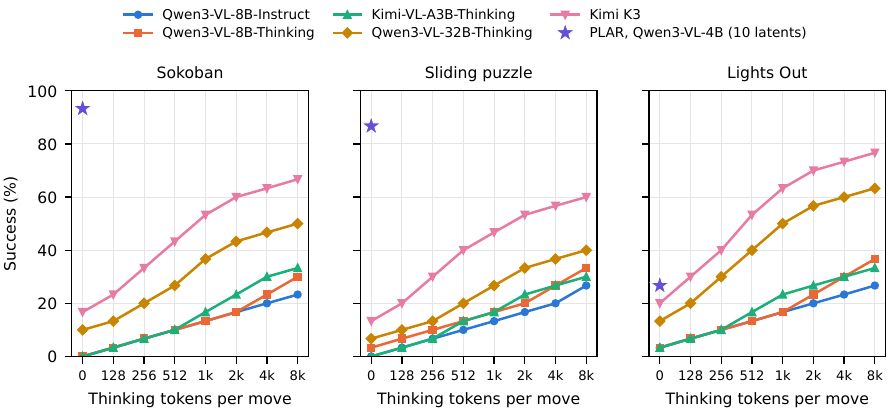}
  \caption{\textbf{Reasoning-budget study per puzzle.} Success of untrained models as their thinking budget per move grows, on 30 puzzles of each type; \subfigref{fig:teaser}{a} shows the mean over the three puzzles. The star marks \name{} on Qwen3-VL-4B, which uses ten latents and no thinking tokens.}
  \label{fig:app-budget}
\end{figure*}

\paragraph{Thinking helps, at a cost that grows with every move.} \Cref{fig:app-budget} and \cref{tab:app-budget} show that success rises with the budget for every model, for example from $2.2\%$ to $33.3\%$ for Qwen3-VL-8B-Thinking, and that the models use almost their full budget at every move. At 8k tokens per move, a 30-move episode thus costs up to 240k thinking tokens. The gains also slow down at large budgets: quadrupling the budget from 2k to 8k tokens adds 6.7 points for both Qwen3-VL-32B-Thinking and Kimi K3. \name{} reaches a similar level without any thinking tokens (\cref{tab:app-budget-plar}): with ten latents per move, every \name{} model, from 3B to 9B parameters, is above every open model at 8k tokens, and \name{} on Qwen3-VL-4B is on par with Kimi K3 at 8k tokens.

\begin{table}[t]
  \centering
  \small
  \setlength{\tabcolsep}{4pt}
  \resizebox{\columnwidth}{!}{%
  \begin{tabular}{@{}lcccc@{}}
    \toprule
    \name{} (10 latents) & Sokoban & Sliding & Lights Out & Mean \\
    \midrule
    Qwen3-VL-4B & 93.3 & 86.7 & 26.7 & 68.9 \\
    Gemma~4 E4B & 90.0 & 83.3 & 20.0 & 64.4 \\
    GLM-4.1V-9B & 96.7 & 93.3 & 36.7 & 75.6 \\
    Qwen2.5-VL-3B & 83.3 & 76.7 & 16.7 & 58.9 \\
    Qwen3.5-4B & 93.3 & 90.0 & 30.0 & 71.1 \\
    \bottomrule
  \end{tabular}}
  \caption{\textbf{\name{} on the budget-study puzzles} (success, \%, phase-1 agents, 30 puzzles each). Compare with the untrained models at 8k thinking tokens per move in \cref{tab:app-budget}.}
  \label{tab:app-budget-plar}
\end{table}

\begin{table*}[t]
  \centering
  \small
  \setlength{\tabcolsep}{6pt}
  \begin{tabular}{@{}lcccccccc@{}}
    \toprule
    Thinking budget per move & 0 & 128 & 256 & 512 & 1k & 2k & 4k & 8k \\
    \midrule
    \rowcolor{groupbg}\multicolumn{9}{c}{\textit{Success (\%), mean over the three puzzles}} \\
    Qwen3-VL-8B-Instruct & 1.1 & 4.4 & 7.8 & 11.1 & 14.4 & 17.8 & 21.1 & 25.6 \\
    Qwen3-VL-8B-Thinking & 2.2 & 5.6 & 8.9 & 12.2 & 15.6 & 20.0 & 26.7 & 33.3 \\
    Kimi-VL-A3B-Thinking & 1.1 & 4.4 & 7.8 & 13.3 & 18.9 & 24.4 & 28.9 & 32.2 \\
    Qwen3-VL-32B-Thinking & 10.0 & 14.4 & 21.1 & 28.9 & 37.8 & 44.4 & 47.8 & 51.1 \\
    Kimi K3 & 16.7 & 24.4 & 34.4 & 45.5 & 54.4 & 61.1 & 64.4 & 67.8 \\
    \midrule
    \rowcolor{groupbg}\multicolumn{9}{c}{\textit{Thinking tokens used per move}} \\
    Qwen3-VL-8B-Instruct & 0 & 119 & 238 & 473 & 936 & 1,864 & 3,752 & 7,438 \\
    Qwen3-VL-8B-Thinking & 0 & 127 & 253 & 506 & 1,011 & 2,019 & 4,038 & 8,061 \\
    Kimi-VL-A3B-Thinking & 0 & 125 & 250 & 497 & 989 & 1,972 & 3,946 & 7,841 \\
    Qwen3-VL-32B-Thinking & 0 & 126 & 252 & 504 & 1,006 & 2,008 & 3,997 & 7,963 \\
    Kimi K3 & 0 & 127 & 254 & 508 & 1,016 & 2,031 & 4,057 & 8,106 \\
    \bottomrule
  \end{tabular}
  \caption{\textbf{Success and cost of thinking at test time.} Untrained models on the three budget-study sets (30 puzzles each); per-puzzle success is in \cref{fig:app-budget}. The budgets 1k to 8k are 1,024 to 8,192 tokens.}
  \label{tab:app-budget}
\end{table*}

\paragraph{Larger budgets on the harder puzzles.} The untrained baselines of \cref{tab:comparison} use 4k thinking tokens per move. \Cref{tab:app-budget-hard} doubles the budget to 8k on the harder sets: success rises by only 1.4 to 2.3 points and stays below $9\%$ for all three models, against $55\%$ to $68\%$ for \name{} with ten latents.

\begin{table*}[t]
  \centering
  \small
  \setlength{\tabcolsep}{5pt}
  \resizebox{\textwidth}{!}{%
  \begin{tabular}{@{}lccccccccc@{}}
    \toprule
    Model & Budget & Harder avg & \texttt{hanoi\_long} & \texttt{lightsout6} & \texttt{maze\_big} & \texttt{sliding3\_long} & \texttt{sliding4\_long} & \texttt{sokoban7} & \texttt{sokoban\_long} \\
    \midrule
    Qwen3-VL-4B-Thinking & 4k & 4.4 & 0 & 3 & 13 & 0 & 0 & 15 & 0 \\
    & 8k & 6.3 & 0 & 5 & 18 & 1 & 0 & 19 & 1 \\
    \midrule
    Gemma~4 E4B & 4k & 3.3 & 0 & 2 & 8 & 0 & 0 & 12 & 1 \\
    & 8k & 4.7 & 0 & 4 & 12 & 1 & 0 & 15 & 1 \\
    \midrule
    GLM-4.1V-9B-Thinking & 4k & 6.4 & 1 & 5 & 17 & 2 & 1 & 19 & 0 \\
    & 8k & 8.7 & 1 & 8 & 23 & 3 & 2 & 23 & 1 \\
    \bottomrule
  \end{tabular}}
  \caption{\textbf{Untrained models on the harder sets with 4k and 8k thinking tokens per move} (success, \%, 100 puzzles per set). The 4k rows are the \emph{No training} row of \cref{tab:comparison}. For comparison, \name{} reaches 59.6, 54.9 and 68.0 on average with ten latents.}
  \label{tab:app-budget-hard}
\end{table*}
\section{Limitations and Future Directions}
\label{app:limitations}

\paragraph{Limitations.} \textbf{(1) Privileged reasoner.} \name{} assumes that, during training, an engine exposes the true state and a solver returns optimal plans; this holds for puzzles and games, where both come at no cost, and the reasoner is needed only to create training targets, never at test time. \textbf{(2) Scope of the evaluation.} Our tasks are rendered puzzles with a discrete action space and a symbolic state that can be written as a grid, which is what allows exact targets for every latent group; graphical user interfaces and natural images have richer states, and we leave them to future work. \textbf{(3) Model scale.} We study models from 3B to 9B parameters from three families, trained with LoRA, which is the range where small agents struggle most to anticipate the consequences of their moves. \textbf{(4) Fixed depth and memory size.} The lookahead depth is chosen at test time rather than by the agent, and the memory has a fixed size of two vectors, which suffices for our memory puzzles.

\paragraph{Future directions.} \textbf{(1) Approximate privileged reasoners.} The most direct extension is to agents that act on graphical interfaces, where the environment's internal state, such as the document object model of a web page or the accessibility tree of an application, plays the role of the board, and the effect of an action on that state can be recorded during training. Unlike our solvers, such reasoners give partial or noisy targets, which raises the question of how accurate the targets of each latent group must be for the lookahead to help, and whether a few exact steps are worth more than many approximate ones. \textbf{(2) Richer targets.} Other privileged signals could be distilled in the same way as boards and moves, for example subgoals several moves ahead, alternative optimal plans, or the value of the states along the plan, which may suit tasks where an exact next state is hard to define. \textbf{(3) Adaptive lookahead.} Accuracy grows with the number of lookahead steps run at test time, but the same depth is used at every move; letting the agent choose its depth, spending more latent steps where the decoded plan is uncertain and fewer where the next move is obvious, would make the cost of reasoning follow the difficulty of each move. \textbf{(4) Learning from play.} Phase~3 rewards only solving the puzzle; since the solver's distance to the goal is available during training, it could also shape the reward of each move, and training the latents jointly with the policy, with the distillation loss kept as a regularizer, may improve the plan itself. \textbf{(5) Larger models.} Applying \name{} to larger models would show whether latent lookahead still helps where thinking in text is already strong. \textbf{(6) Learning the reasoner.} When no engine is available at all, the privileged reasoner could itself be learned, for example as a world model or a value function trained with information the agent does not see, and then distilled into the agent's latents in the same way.

\end{document}